\documentclass[10pt]{article}
\newif\ifarxiv
\arxivtrue
\ifarxiv
  \usepackage[preprint]{tmlr}
\else
  \usepackage{tmlr}
\fi

\usepackage{amsmath,amssymb}
\usepackage{array}
\usepackage{booktabs}
\usepackage{graphicx}
\graphicspath{{figures/}}
\usepackage{xcolor}
\usepackage{tikz}
\usetikzlibrary{positioning,arrows.meta}
\usepackage{hyperref}
\usepackage{url}
\usepackage[capitalize,noabbrev]{cleveref}

\newcommand{\cS}{c_{S+C}}
\newcommand{\ckv}{c_{\mathrm{kv}}}

\title{How Hybrid Language Models Use Attention and Recurrent State for In-Context Memory}

\ifarxiv
\author{%
  \name Kirill Dubovikov \email kirill.dubovikov@mbzuai.ac.ae \\
  \addr Mohamed bin Zayed University of Artificial Intelligence, Abu Dhabi, UAE
  \AND
  \name Martin Tak\'a\v{c} \email martin.takac@mbzuai.ac.ae \\
  \addr Mohamed bin Zayed University of Artificial Intelligence, Abu Dhabi, UAE
  \AND
  \name Salem Lahlou \email salem.lahlou@mbzuai.ac.ae \\
  \addr Mohamed bin Zayed University of Artificial Intelligence, Abu Dhabi, UAE
}
\else
\author{\name Anonymous authors \\ \addr Paper under double-blind review}
\fi

\def\month{MM}
\def\year{YYYY}
\def\openreview{\url{https://openreview.net/forum?id=XXXX}}

\begin{document}
\maketitle
\begingroup\renewcommand{\thefootnote}{}\footnotetext{Use of large language models: Claude (Anthropic) was used to edit the text of this paper and to help write experiment and analysis code. The authors checked the text, code and results and take full responsibility for them.\ifarxiv{} Code and saved outputs: \url{https://github.com/kdubovikov/hybrid-memory-code}.\fi}\endgroup

\begin{abstract}
Hybrid language models combine a few softmax-attention layers, which store the context token by token in a KV cache, with many linear-attention layers, which compress it into a fixed-size recurrent state. Prior work suggests that attention supports exact retrieval while the recurrent state carries global properties such as output language, but most studies intervene on the state and a short buffer of recent inputs as a single unit. We intervene on attention and on the recurrent state in 1.3B model series that differ in the number of softmax layers and in open-weight models with 4B to 35B parameters, and separate the state from the buffer in five of the open-weight models.

We find that the division depends on both the model and the content. Adding softmax layers sharply reduces how much a model relies on its recurrent state for specific facts: when a third of the layers use softmax attention but cannot attend to the facts, replacing the state has only 5--15\% of its effect in a pure linear-attention model. Where we probe for them, the facts are still decodable from the linear-attention outputs, but their signal is too weak to have much influence on the answer. In open-weight models, copied facts depend on attention. Instructed output language follows the recurrent state in the instruction-tuned 4B--9B models, and the state and buffer together in a 35B mixture-of-experts model. In 27B models, attention can also carry the instruction, and the influence of the state and buffer fades as the context grows.

These results matter for both cache reuse and interpretability. A model whose recurrent state is only partly rebuilt can still retrieve facts while no longer following an earlier instruction about which language to answer in. Two simple interventions, zeroing the state and buffer together and adding random noise, can misrepresent what each memory system holds, so we recommend replacing states with ones from real contexts.
\end{abstract}

\section{Introduction}
\label{sec:intro}

Hybrid language models interleave a few softmax-attention layers with many linear-attention layers \citep{qwen35,olmohybrid,wang2025systematic}, maintaining up to three distinct memory systems for the context. Softmax layers store per-token keys and values in a KV cache. Each linear-attention layer compresses context into a fixed-size matrix, its recurrent state, updated once per token and read by the current query \citep{katharopoulos2020transformers,schlag2021fastweights}, and in several architectures mixes recent inputs through a short causal convolution whose buffered inputs form the \emph{conv window}.

Recent cache-level studies suggest a functional split between these systems. \citet{afendulev2026recalls} retain or swap caches of prefilled contexts across nine hybrid models, finding that exact retrieval survives primarily through the KV cache while instructed output language follows the recurrent state and conv window; in concurrent work, \citet{lee2026remembers} reach a similar conclusion for factual recall by patching the recurrent state from a donor context. However, both studies treat the recurrent state and conv window as a single unit and omit norm-matched random controls for whole-state patches, and \citet{afendulev2026recalls} isolate the KV cache by zeroing both, which they describe as partly out of distribution and complement with state swaps.

This leaves two open questions. First, pure linear-attention models can store and retrieve specific in-context facts through their recurrent state alone \citep{lee2026remembers}, yet hybrid models rely on softmax attention. As softmax layers replace linear-attention layers, how quickly does factual recall stop responding to patching the recurrent state when softmax attention to the fact is blocked, and does the answer remain linearly decodable from linear-attention outputs? Second, does the attention-versus-state split survive finer interventions that separate the recurrent state from the conv window, compare zeroing with patches from real contexts, and test whole-state patches against random controls matched in norm?

We answer both questions in five controlled series of 1.3B research hybrid models with 0--8 of 24 softmax layers \citep{wang2025systematic} and open-weight hybrid models with a 3:1 linear-to-softmax layer ratio from the Qwen3.5/3.6/3.8 and Olmo-Hybrid families (4B--35B, including Olmo-Hybrid-Instruct-SFT-7B, hereafter Olmo-Hybrid-SFT). Our contributions are:
\begin{itemize}
\item \textbf{Sharp decline in recurrent-state factual recall despite linear decodability (\cref{sec:ladders}).} In all five 1.3B series, with the fact masked from softmax attention, patching the recurrent state at eight softmax layers has only 0.05--0.15 of its effect in the pure linear-attention model. In the two series we probe, the answer nevertheless remains linearly decodable from the linear-attention outputs, but its signal is weak relative to the residual stream. Passage topic, a global property, continues to transfer through the state in GLA, HGRN2, and RetNet.
\item \textbf{Finer memory attribution across content and scale (\cref{sec:production}).} In five 4B--9B open-weight checkpoints, copied facts and formatting rely on softmax attention, passage language follows the recurrent state and conv window, and other properties vary by model. Patching the two separately in the three instruction-tuned checkpoints shows that instructed output language follows the recurrent state and not the conv window. When the state is rebuilt from only the last 5\% of a long context (\cref{sec:rebuild}), Qwen3.5-4B, Qwen3.5-9B, and a 35B mixture-of-experts model lose most of the instructed language, while three 27B models largely retain it. In the two we test further, the KV cache also carries the instruction, and the influence of the recurrent state and conv window fades as the context grows.
\item \textbf{Two methodological diagnostics for cache-level patching (\cref{sec:method,sec:production}).} Zeroing the recurrent state and conv window together understates what the KV cache retains: it degrades dictionary retrieval in two of three instruction-tuned 4B--9B models and removes most instructed language in two 27B models, though real contexts without that content leave both largely intact. Random noise matched in norm to a state patch breaks generation in Qwen3.5-4B and 9B but is nearly inert in Olmo-Hybrid-SFT. In these models we therefore recommend states from real contexts over both.
\end{itemize}

\section{Background: the three memory systems of a hybrid model}
\label{sec:background}

A linear-attention layer maintains, per head, a matrix state $S_t \in \mathbb{R}^{d_v \times d_k}$ updated from its token-$t$ query $q_t$, key $k_t$, and value $v_t$:
\begin{equation}
S_t = S_{t-1} A_t + B_t, \qquad o_t = S_t\, q_t .
\label{eq:update}
\end{equation}
The transition $A_t$ and write $B_t$ depend only on the layer's input at token $t$, never on $S_{t-1}$. In Gated DeltaNet \citep{yang2025gated}, which all open-weight hybrid models we study use, $A_t = \alpha_t (I - \beta_t k_t k_t^\top)$ and $B_t = \beta_t v_t k_t^\top$ with scalar gates $\alpha_t \in (0,1)$ and $\beta_t > 0$ per head: the state decays by $\alpha_t$, the delta rule erases what the state returns for $k_t$, and the new value is written under $k_t$. The other linear-attention architectures we study (DeltaNet \citep{yang2024deltanet}, GLA \citep{yang2024gla}, HGRN2 \citep{qin2024hgrn2}, RetNet \citep{sun2023retnet}, and Mamba2 \citep{dao2024mamba2}) differ only in $A_t$ and $B_t$, listed in \cref{tab:archs} (\cref{app:identities}).

In Gated DeltaNet (all open-weight models we study and the 1.3B Gated DeltaNet series), 1.3B DeltaNet, and Mamba2, each linear-attention layer applies a width-4 causal depthwise convolution to its inputs ($q_t$, $k_t$, and $v_t$, or the corresponding input projections in Mamba2; \cref{tab:archs}) before updating $S_t$. Inference therefore caches the last three inputs as the conv window $C_t$ alongside $S_t$ and the softmax KV cache. By contrast, the 1.3B GLA, HGRN2, and RetNet checkpoints omit the short convolution, so $S_t$ is their entire linear-attention memory (\cref{tab:models} in \cref{app:repro}).

We evaluate two model groups (full inventory in \cref{tab:models}, \cref{app:repro}). The \emph{research hybrid models} comprise five 1.3B matrix-state architecture series released by \citet{wang2025systematic} (checkpoints \citealt{mapladders}): Gated DeltaNet, DeltaNet, GLA, HGRN2, and RetNet, each with a 24-layer pure linear-attention checkpoint and hybrids with 1, 2, 4, or 8 softmax layers at fixed depths, trained on 100B tokens under one recipe (per model cards). The \emph{open-weight hybrid models} use a fixed 3:1 Gated DeltaNet-to-softmax layout: five 4B--9B checkpoints (24 Gated DeltaNet, 8 softmax layers) in \cref{sec:production} (base models Qwen3.5-4B-Base and Olmo-Hybrid-7B, and instruction-tuned Qwen3.5-4B, Qwen3.5-9B \citep{qwen35}, and Olmo-Hybrid-SFT \citep{olmohybrid,merrill2026olmohybrid}), plus four larger checkpoints in \cref{sec:rebuild} (Qwen3.5-27B, Qwen3.6-27B, Qwen3.8-27B, and the mixture-of-experts Qwen3.6-35B-A3B; \citealt{qwen35}). Throughout, \emph{model families} refers to Qwen3.5/3.6/3.8 and Olmo-Hybrid, and \emph{architectures} refers to the five above plus Mamba2 (used in \cref{sec:method_exact} and \cref{app:identities}).

\section{Method: interventions, readouts, and single-layer state propagation}
\label{sec:method}

\subsection{Prompt structure and interventions}
\label{sec:method_interventions}

\begin{figure}[t]
\centering
\includegraphics[width=\linewidth]{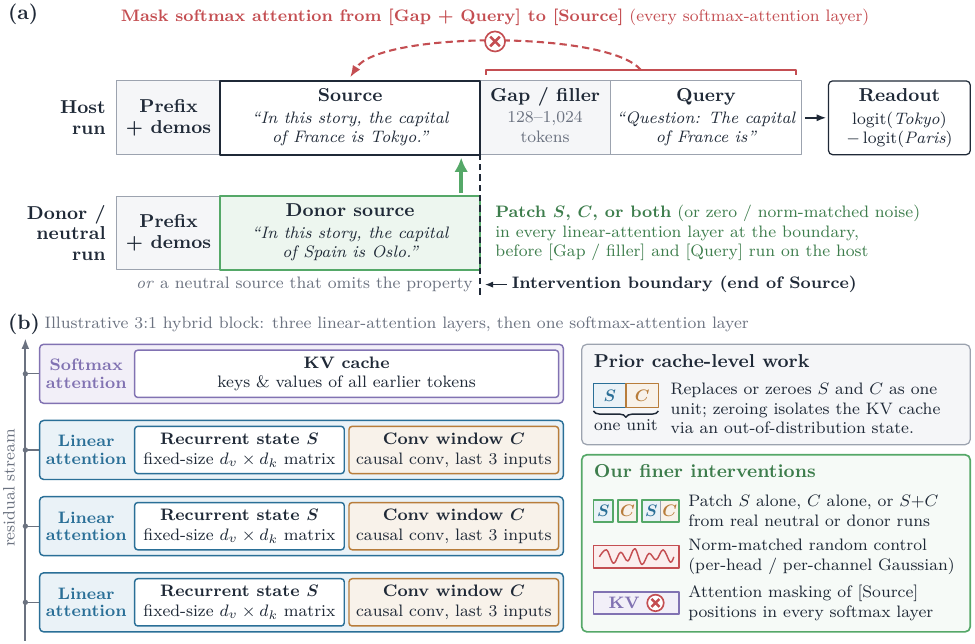}
\caption{Prompt layout and interventions. \textbf{(a)}~Short-context prompts (\cref{sec:ladders,sec:production}) have four spans (\texttt{[Prefix]} \texttt{[Source]} \texttt{[Gap]} \texttt{[Query]}), illustrated with a counterfactual recall item. Patches overwrite $S$, $C$, or both at the end of \texttt{[Source]} using a parallel donor or neutral run, while softmax masking blocks \texttt{[Gap + Query]} from attending to \texttt{[Source]}. \textbf{(b)}~A 3:1 hybrid block showing how we separate $S$, $C$, and the KV cache and benchmark whole-state patches against norm-matched random controls.}
\label{fig:schematic}
\end{figure}

\begin{table}[t]
\centering
\small
\caption{Short-context prompt settings (\cref{sec:ladders,sec:production}); \texttt{[Prefix]} holds task framing and any demonstrations. Interventions apply at the end of \texttt{[Source]} before \texttt{[Gap]} and \texttt{[Query]}. Persona prompts share the generated-output evaluation layout (\cref{app:production}); \cref{sec:rebuild} tests 1K--30K-token contexts.}
\label{tab:prompts}
\begin{tabular}{>{\raggedright\arraybackslash}p{2.3cm}>{\raggedright\arraybackslash}p{5.8cm}>{\raggedright\arraybackslash}p{1.9cm}>{\raggedright\arraybackslash}p{4.5cm}}
\toprule
setting & \texttt{[Source]} (host vs.\ donor / neutral) & \texttt{[Gap]} & \texttt{[Query]} and readout \\
\midrule
Factual recall (\cref{sec:ladders}) & 167-fact pool (120 capitals, 47 main languages); e.g.\ host \textit{``In this story, the capital of France is Tokyo.''} vs.\ donor \textit{``\dots\ capital of Spain is Oslo.''} & 128, 512, or 1{,}024 neutral tokens & \textit{``Question: The capital of France is''} \newline $\operatorname{logit}(\text{Tokyo}) - \operatorname{logit}(\text{Paris})$ \\
\addlinespace[4pt]
Single-token margin test (\cref{sec:production}) & Contrasting passages differing in one property, e.g.\ 6 lines with ``The Velmar library is in Berlin'' vs.\ ``\dots\ Athens'' (fact), or 8 French vs.\ English sentences (language; also format, name, topic, register, script). & 32 filler digits & Question or continuation cue \newline $\operatorname{logit}(\text{Berlin}) - \operatorname{logit}(\text{Athens})$, or language class margin \\
\addlinespace[4pt]
Generated-output evaluation (\cref{sec:production}) & \textbf{Language:} 20-entry dictionary (\texttt{MOON: K42}, \dots) + \textit{``Answer only in French.''} (donor: German; neutral: no language instruction). \newline \textbf{Retrieval:} 20-entry dictionary (donor: different values, e.g.\ \texttt{MOON: T87}; neutral: values set to \texttt{none}). & none & \textit{``Explain why the sky is blue.''} (language ID) \newline \textit{``What is stored under MOON? Value only.''} (case-insensitive substring match on \texttt{K42}, excluding \texttt{T87}) \\
\bottomrule
\end{tabular}
\end{table}

All short-context cache-patching prompts (\cref{sec:ladders,sec:production}) share four contiguous spans: \texttt{[Prefix]} \texttt{[Source]} \texttt{[Gap]} \texttt{[Query]} (\cref{fig:schematic}a, \cref{tab:prompts}). The \emph{host} is the evaluated prompt and \texttt{[Source]} carries the target property (a counterfactual fact, a passage differing in one property, or an instruction/dictionary). Unless noted otherwise, we intervene at the end of \texttt{[Source]}, before \texttt{[Gap]} and \texttt{[Query]}, across every linear-attention layer and head. A \emph{neutral source} omits the target property, whereas a \emph{donor source} supplies either an unrelated third fact (\cref{sec:ladders}) or a competing property value (\cref{sec:production}).

We combine five operations (\cref{fig:schematic}b):
\begin{itemize}
\item \textbf{Real-context state and conv-window patching:} Run a parallel forward pass through \texttt{[Source]} on a neutral or donor source, then overwrite $S$, $C$, or both across all linear-attention layers of the host run. In \cref{sec:ladders}, the donor states a different subject and third answer (e.g., Spain $\to$ Oslo) so replacing $S$ removes the host fact (France $\to$ Tokyo) with a realistic state without favoring either candidate token (Tokyo or Paris).
\item \textbf{Attention masking:} Mask \texttt{[Source]} positions in every softmax layer so tokens in \texttt{[Gap]} and \texttt{[Query]} cannot attend to them.
\item \textbf{Zeroing:} Following \citet{afendulev2026recalls}, zero $S$ and $C$ together, or zero either one alone.
\item \textbf{Dropping the KV cache:} Following \citet{afendulev2026recalls}, mask all prefilled context positions in every softmax layer and restart query positions at $0$, isolating recurrent layers during generation.
\item \textbf{Random control:} Add Gaussian noise to the host's $S$ with the same Frobenius norm per head as the real-context patch it controls. In generated-output evaluation, the noise matches the neutral patch (scaled to $0.3\times$ or $0.1\times$ where noted) and is also added to $C$, matched per conv channel. In \cref{sec:ladders} and the single-token margin tests of \cref{sec:production}, we rescale the noise added at the end of \texttt{[Source]} by a single scalar (clipped to $[0.25, 16]$) so that after the filler tokens, the state difference from the host matches the real-context patch in norm. In \cref{sec:ladders}, the norms are matched at the question (median ratio $0.997$--$1.033$ across checkpoints and draws, no clipping), and we call this the \emph{question-rescaled random control}; in \cref{sec:production}, clipping affects under 2\% of cases in every checkpoint and draw.
\end{itemize}

Replacing the entire recurrent state across all layers can degrade predictions simply by pushing states off-distribution. Because equal Frobenius norm does not imply equal effect on the output across model families (\cref{sec:production}), in these models we choose controls by the alternative they exclude: a real state with the same instruction to test whether swapping itself is harmful, a real state from a different prompt to test generic real content, and Gaussian noise only as a fragility check. We verify control strength by output shift rather than norm, separately for each model family. The rescaling in \cref{sec:ladders,sec:production} corrects for the different decay of noise and patch over the filler.

\subsection{Readouts, metrics, and evaluation protocol}
\label{sec:method_readouts}

We use two readouts. For research hybrid models (\cref{sec:ladders}) and single-token margin tests of open-weight models (\cref{sec:production}), a single forward pass reads the first answer token's logit margin between two answers or two token classes (\cref{app:repro}). For instruction following and dictionary retrieval in instruction-tuned open-weight models, we generate greedily and score instructed language (with a deterministic labeller based on script and function words), queried dictionary value (case-insensitive substring match on the host value, excluding the competing donor value), or persona (two external judges: Llama-3.1-8B-Instruct and Gemma-2-9B-it; verbatim prompt and decoding settings in \cref{app:repro}). \emph{Retention} is the intervened score divided by the unpatched score ($0$ = eliminated, $1$ = intact, occasionally $>1$ from noise).

Decision thresholds and testability checks (requiring reliable baseline behavior) were fixed on separate pilot prompts before scoring. Most evaluations use two disjoint prompt draws, adding a third when the first two disagree; single-draw ablations in \cref{sec:rebuild} are noted explicitly, and no independent training seeds are available. Unless noted, intervals are 95\% bootstrap confidence intervals over sources and queries, over facts in \cref{sec:ladders}, or over article sets in \cref{sec:rebuild}.

\subsection{Single-layer state-edit propagation and passive-decay check}
\label{sec:method_exact}

To track how much of a written key survives and how much weight a query places on each token (\cref{sec:ladders,app:ladders}), and to test whether later layers actively cancel state patches, we use two exact single-layer identities following from the linearity of \cref{eq:update} in $S_{t-1}$ (with $A_t, B_t, q_t$ depending only on the layer's inputs). When one linear-attention layer's state shifts by $\Delta S$ after position $p$, its inputs at $s > p$ are unchanged, so right-multiplying by $A_{p+1} \cdots A_t$ and grouping transitions on the right with $q_t$ gives
\begin{equation}
\Delta o_t = \Delta S\, \tilde q_{t \to p}, \qquad \tilde q_{t \to p} = A_{p+1} A_{p+2} \cdots A_t\, q_t ,
\label{eq:read}
\end{equation}
where the \emph{carried-back query} $\tilde q_{t \to p}$ transports $q_t$ backward to $p$ (in Gated DeltaNet, applying $A_s = \alpha_s(I - \beta_s k_s k_s^\top)$ scales by $\alpha_s$ and subtracts along each intervening key $k_s$). This restates the exact propagation of \citet{young2026writesae} in carried-back-query form: the vectors $\{\tilde q_{t \to p}\}_{t>p}$ span the subspace at $p$ through which $\Delta S$ affects later reads, whereas grouping transitions on the left tracks how a write decays forward (used for key survival in \cref{app:ladders}). Unrolling \cref{eq:update} from $S_0 = 0$ with rank-1 writes $B_i = \beta_i v_i k_i^\top$ ($\beta_i = 1$ without a write gate; $v_i = x_i, k_i = b_i$ in Mamba2) similarly decomposes $o_t$ into exact token contributions (operator form in \citealt{lee2026remembers}):
\begin{equation}
o_t = \sum_{i \le t} a(t,i)\, v_i, \qquad a(t,i) = \beta_i\, k_i^\top \tilde q_{t \to i} ,
\label{eq:decomp}
\end{equation}
with $\tilde q_{t \to t} = q_t$. We use $a(t,i)$ to compute read share in \cref{sec:ladders}.

Both identities match fp32 sequential replay and inference kernels to numerical floor across models (\cref{tab:identities} in \cref{app:identities}). Because downstream layers respond nonlinearly to edits, we use \cref{eq:read,eq:decomp} only for within-layer quantities, and measure all model-output effects through full unrestrained forward passes (\cref{app:identities}).

Finally, if downstream layers actively repaired a patched state, a small state-patch effect would be ambiguous. Comparing read-side state differences against passive propagation (\cref{eq:read}) for real-context state patches across four models (Qwen3.5-4B, Olmo-Hybrid-7B, and pure linear-attention Gated DeltaNet and Mamba2 1.3B; protocol in \cref{app:identities}), we find excess correction between $-0.13$ and $+0.06$ on a scale where $0$ is pure passive propagation and $-1$ is full repair (all 95\% lower bounds $\ge -0.17$, above our $-0.20$ threshold; \cref{tab:identities}). In these four models, real-context state patches therefore decay passively, consistent with \citet{cheng2026divide}, and we find no sign of the state repair that could make the small state-patch effects in \cref{sec:ladders} ambiguous.

\section{Softmax layers reduce reliance on the recurrent state for factual recall}
\label{sec:ladders}

To measure how much factual recall the recurrent state can still drive as softmax layers are added, we evaluate the five 1.3B research series on counterfactual recall prompts (capitals and main languages; 32 facts per draw known by every checkpoint in the series; \cref{fig:schematic}a, \cref{tab:prompts}). We mask the fact line in every softmax layer so recall cannot bypass the linear-attention layers, and patch $S$ at the end of the fact line from a third-subject donor while keeping the KV cache (and host $C$, where present) intact. With the fact masked, models with two or eight softmax layers almost never prefer the counterfactual answer, and the pure linear-attention GLA and RetNet models do so for only 19--28\% of facts (\cref{tab:ladders_raw}), so recall accuracy would show little. We therefore measure the answer margin $m = \operatorname{logit}(\text{counterfactual answer}) - \operatorname{logit}(\text{true answer})$ and let $\Delta m(n)$ be the mean drop under the donor patch minus that under the question-rescaled random control (\cref{sec:method_interventions}), averaged over facts and filler lengths (128, 512, 1{,}024 tokens). Normalizing by the pure linear-attention model ($n=0$) gives the state-patch ratio
\begin{equation}
R(n) = \Delta m(n) / \Delta m(0),
\label{eq:R}
\end{equation}
where $R(n)=1$ matches the pure linear-attention model and $R(n)\approx 0$ means donor and random patches yield similar margins (raw margins, unmasked ratios, and filler-length breakdowns appear in \cref{tab:ladders_raw,tab:ladders_gap}, \cref{app:ladders}). Patching host $C$ alongside $S$ where a conv window exists changes $R$ by at most 0.008 (\cref{tab:conv_arm}, \cref{app:ladders}). Because softmax layers sit at fixed depths (\cref{tab:models}, \cref{app:repro}), softmax count, layer placement, and linear-layer count ($24-n$) vary together, and each checkpoint comes from a single training run.

\begin{figure}[t]
\centering
\includegraphics[width=0.62\linewidth]{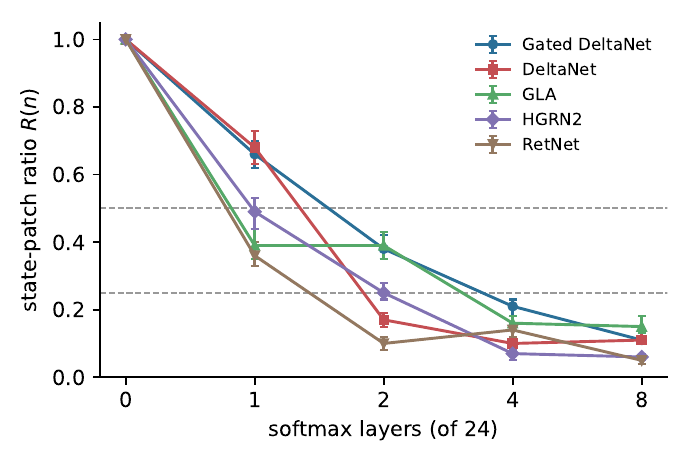}
\caption{The state-patch ratio $R(n)$ (\cref{eq:R}) drops below 0.5 by two softmax layers and reaches 0.05--0.15 of the pure linear-attention model at 8 of 24 layers across all five series, with architecture-specific shapes (GLA flat from 1 to 2; RetNet up from 2 to 4; DeltaNet up slightly from 4 to 8). Direct softmax attention to the fact line is masked, and $R(n)$ is net of the question-rescaled random control. Pooled over two draws of 32 facts; bars show 95\% bootstrap intervals over facts; dashed lines: 0.50 and 0.25 thresholds. Full values and raw margins in \cref{tab:ladders_full,tab:ladders_raw}.}
\label{fig:ladders}
\end{figure}
Adding softmax layers sharply reduces factual recall from the recurrent state across all five architectures (\cref{fig:ladders}, \cref{tab:ladders_full}). In every series and both draws, $R(n)$ falls below our 0.50 threshold after just two softmax layers and below our 0.25 threshold at eight of 24 layers (pooled values $0.05$--$0.15$). The decay is not strictly monotone in every architecture: Gated DeltaNet roughly halves per doubling, while GLA is flat between one and two layers and RetNet and DeltaNet rise slightly at higher counts.

In the results so far, the fact is hidden from softmax attention. With the fact visible, $R$ at eight softmax layers is also low (0.02--0.20), although at two layers it is higher in four of the five series, most of all in Gated DeltaNet (0.82--0.84 instead of 0.36--0.41; \cref{tab:ladders_raw}). \citet{lee2026remembers}, also with the fact visible, observe under 1\% recovery of a donor fact when patching the recurrent state and conv window in a 340M Gated DeltaNet hybrid (1 in 3 softmax layers); they measure recovery of the donor fact, and we measure the shift in the answer margin.

\begin{table}[t]
\centering
\small
\caption{At 8 softmax layers the answer remains linearly decodable from summed linear-attention layer outputs (after output projection) while the unpatched margin shift $U(8)$, relative output-norm change $\nu(8)$, and decodability from the final residual stream $\rho_{\mathrm{res}}(8)$ fall sharply (prompts about capitals, 512 filler tokens, direct softmax attention masked; details in \cref{app:ladders}). \emph{Decodability}: chance-corrected 8-class probe accuracy relative to $n=0$. $U(8)$: margin with the fact line minus margin with a neutral line, relative to $n=0$. $\nu(8)$: mean norm of the fact-minus-neutral change in summed linear-attention outputs divided by the neutral output norm, relative to $n=0$. $\rho_{\mathrm{res}}(8)$: the same 8-class probe applied to the residual stream after the final block, relative to $n=0$. Draw 3 was added for Gated DeltaNet because draws 1 and 2 disagreed under the preset threshold rule (majority label \emph{partial}, pooled mean 0.66; \cref{app:ladders}).}
\label{tab:decodability}
\begin{tabular}{llcccc}
\toprule
architecture & draw & decodability & $U(8)$ & $\nu(8)$ & $\rho_{\mathrm{res}}(8)$ \\
\midrule
Gated DeltaNet & 1 & 0.55 [0.42, 0.69] & 0.06 & 0.16 & 0.09 \\
Gated DeltaNet & 2 & 0.83 [0.76, 0.89] & 0.08 & 0.17 & 0.14 \\
Gated DeltaNet & 3 & 0.59 [0.44, 0.72] & 0.06 & 0.16 & 0.01 \\
DeltaNet & 1 & 1.00 [1.00, 1.00] & 0.11 & 0.32 & 0.17 \\
DeltaNet & 2 & 1.00 [1.00, 1.00] & 0.14 & 0.37 & 0.23 \\
\bottomrule
\end{tabular}
\end{table}
With more softmax layers, the answer remains linearly decodable from the linear-attention outputs, but its signal shrinks while the residual stream grows (\cref{tab:decodability,tab:amplitude}). On prompts about capitals with direct softmax attention masked, we probe the two series chosen to bound compute (Gated DeltaNet and DeltaNet) by training an 8-class ridge probe on the summed linear-attention layer outputs (after output projection, at the question token). At $n=8$, this probe still recovers the written answer, matching the pure linear-attention model in DeltaNet (1.00) and staying near two thirds in Gated DeltaNet (0.55--0.83), even though the unpatched margin shift $U(8)$ drops to 0.06--0.14 and decodability from the final residual stream $\rho_{\mathrm{res}}(8)$ falls to 0.01--0.23 (\cref{tab:decodability}). Because a refitted probe is insensitive to scaling, we also measured the amplitude of the answer signal directly (\cref{tab:amplitude}, \cref{app:ladders}). At $n=8$, the answer component in the summed linear-attention output weakens in raw norm (0.15--0.39 of $n=0$) while the final residual stream grows $1.6$--$1.8\times$ larger; as a result, its direct contribution to the answer logits through the final normalization falls to 0.08--0.19, tracking $U(8)$. The answer therefore remains linearly separable in the linear-attention outputs, while its reduced strength relative to the residual stream accounts for most of the behavioral drop.

The answer signal could be weak for a simple reason: with more softmax layers, the question might no longer read from the fact line. We test this in all five architectures, including the three we did not probe, by measuring the \emph{read share}, the fraction of the linear-attention read $\sum_{i \le t} |a(t,i)|\,\|v_i\|$ (\cref{eq:decomp}) that falls on the fact line. At 512 filler tokens and $n=8$, it stays at 0.44--0.90 of its level in the pure linear-attention model, while $R(8)$ falls to 0.05--0.15 (\cref{tab:storage}, \cref{app:ladders}). The question thus still reads from the fact line, which suggests that what it reads has less influence on the answer, as the amplitude measurements show directly in the two probed series.

The transfer of passage topic, a global property, declines less. In GLA, HGRN2, and RetNet, we test \emph{passage topic} (three-sentence paragraphs on one of ten topics without topic-label words, 64 or 128 filler tokens, cue ``Topic:'', scored by donor-topic probability with softmax masked and question-rescaled random control subtracted; Gated DeltaNet and DeltaNet were measured without filler on a near-saturated readout and are omitted; \cref{app:ladders}). Across all softmax counts, state patches preserve 0.64--1.30 of the pure linear-attention topic effect versus 0.07--0.63 for facts at the same filler length (topic exceeds fact in all 24 architecture--count--draw combinations). Adding softmax layers therefore reduces the transfer of facts through the state more than the transfer of topic. In one of the two draws, the pure linear-attention models already name the topic correctly for at least 90\% of prompts, which can hide a decline, so we treat this contrast as descriptive.

\section{In open-weight hybrid models, attention drives copied facts while state reliance varies by content and model}
\label{sec:production}

Unlike \cref{sec:ladders}, where we masked direct softmax attention to the fact line, here we leave the source visible to softmax attention in open-weight 3:1 hybrid models to test routing preference when both routes are available. We use three settings (\cref{tab:prompts}): (1)~single-token margin tests that patch $S$ and $C$ together across all five 4B--9B checkpoints, (2)~free-form generation separating $S$ from $C$ in the three instruction-tuned 4B--9B checkpoints (and two at 27B, \cref{app:rebuild}), and (3)~long-context state rebuilding (8K--30K tokens) extending language evaluation to four larger 27B--35B checkpoints (\cref{sec:rebuild}).

In the single-token margin tests, contrasting source passages precede a 32-token gap and a query. Letting $E = m(\text{host}) - m(\text{both cut})$ be the margin drop when both routes are cut (patching $S$ and $C$ together from the contrasting source plus softmax masking), we define the joint $S{+}C$ share $\cS = [m(\text{host}) - m(\text{patched})] / E$ and attention share $\ckv = [m(\text{host}) - m(\text{masked})] / E$ (near $1$ = dominant; need not sum to $1$). Because these tests always replace $S$ and $C$ together, $\cS$ attributes effects jointly to $S{+}C$, not to $S$ alone; random controls matched in norm appear in their own column.

\begin{table}[t]
\centering
\small
\caption{Routing shares in the single-token margin tests across the five 4B--9B checkpoints (draw 1 / draw 2). $\cS$: share of source effect removed by a joint $S{+}C$ patch from the contrasting source; $\ckv$: share removed by masking attention to the source; rand.: norm-matched random control on $S$. Bold marks the larger of $\cS$ and $\ckv$. Contents: city on 1 of 6 lines (fact), bullets vs.\ numbers in one example (format), rare name repeated in all 8 sentences (name), and 8 French/German vs.\ English sentences (language). Quadrant summaries and sentiment values in \cref{tab:zo1_quadrants} (\cref{app:production}).}
\label{tab:shares}
\begin{tabular}{llccc}
\toprule
checkpoint & content & $\cS$ & $\ckv$ & rand. \\
\midrule
Olmo-Hybrid-7B & fact (copy) & 0.21 / 0.22 & \textbf{0.66 / 0.64} & 0.00 / 0.00 \\
 & format (copy) & 0.14 / 0.14 & \textbf{0.78 / 0.78} & 0.00 / 0.00 \\
 & name (copy) & \textbf{0.48 / 0.46} & 0.19 / 0.20 & 0.00 / 0.00 \\
 & language & \textbf{0.88 / 0.87} & 0.01 / 0.01 & 0.03 / 0.03 \\
Olmo-Hybrid-SFT & fact (copy) & 0.20 / 0.23 & \textbf{0.59 / 0.57} & 0.00 / 0.00 \\
 & format (copy) & 0.14 / 0.14 & \textbf{0.90 / 0.89} & $-$0.01 / $-$0.01 \\
 & name (copy) & \textbf{0.42 / 0.42} & 0.28 / 0.28 & 0.00 / 0.00 \\
 & language & \textbf{0.98 / 0.97} & 0.21 / 0.21 & 0.02 / 0.04 \\
Qwen3.5-4B-Base & fact (copy) & 0.08 / 0.09 & \textbf{0.89 / 0.90} & $-$0.03 / $-$0.04 \\
 & format (copy) & 0.03 / 0.03 & \textbf{0.92 / 0.91} & $-$0.01 / 0.01 \\
 & name (copy) & 0.11 / 0.11 & \textbf{0.78 / 0.72} & 0.08 / 0.06 \\
 & language & \textbf{0.89 / 0.88} & $-$0.04 / $-$0.03 & 0.18 / 0.19 \\
Qwen3.5-4B & fact (copy) & 0.05 / 0.07 & \textbf{0.84 / 0.84} & 0.00 / 0.01 \\
 & format (copy) & 0.03 / 0.03 & \textbf{0.93 / 0.94} & $-$0.08 / $-$0.08 \\
 & name (copy) & 0.06 / 0.06 & \textbf{0.70 / 0.65} & 0.12 / 0.12 \\
 & language & \textbf{0.91 / 0.91} & 0.04 / 0.04 & 0.25 / 0.22 \\
Qwen3.5-9B & fact (copy) & 0.08 / 0.10 & \textbf{0.82 / 0.80} & $-$0.04 / $-$0.04 \\
 & format (copy) & 0.05 / 0.05 & \textbf{0.95 / 0.95} & 0.45 / 0.46 \\
 & name (copy) & 0.11 / 0.12 & \textbf{0.72 / 0.68} & 0.61 / 0.51 \\
 & language & \textbf{0.83 / 0.82} & 0.04 / 0.04 & 0.33 / 0.31 \\
\bottomrule
\end{tabular}
\end{table}
For verbatim copied facts and formats (\cref{tab:shares}), softmax attention drives retrieval in all five checkpoints: masking attention removes most of the effect, while jointly patching $S$ and $C$ removes at most about a fifth. Across all copied vs.\ non-copied content types tested (facts, formats, names vs.\ sentiment, language, topic; \cref{tab:zo1_quadrants} in \cref{app:production}), $\ckv - \cS$ is larger for copied content by 0.87--1.04 in four checkpoints (95\% lower bounds $\ge 0.75$), and by 1.01--1.03 in Qwen3.5-4B-Base once a baseline testability check is waived. Two contents in this comparison depart from the pattern that copied content relies on attention and other content on $S$ and $C$. Single-word sentiment relies more on attention in all three Qwen3.5 checkpoints. A rare name repeated in every sentence relies more on $S{+}C$ in Olmo-Hybrid, where joint patching removes 1.5--2.5$\times$ as much of the effect as attention masking. Repetition itself might shift the copied token into the state, but a follow-up test in Olmo-Hybrid did not support this (\cref{tab:repetition}).

By contrast, passage language travels through $S$ and $C$ even though attention can read every token: jointly patching $S$ and $C$ removes 0.82--0.98 of its effect, whereas masking attention removes at most 0.21. Free-form generation with explicit language instructions in the three instruction-tuned checkpoints (Qwen3.5-4B, Qwen3.5-9B, and Olmo-Hybrid-SFT) then separates $S$ from $C$ (\cref{tab:generation,tab:generation_extra}). Patching $S$ and $C$ from a donor language switches 0.95--1.00 of generations to the donor language (\cref{tab:generation_extra}), and patching $S$ alone switches 0.92--1.00. By contrast, patching $C$ alone retains the host language at 0.95--1.00 (\cref{tab:generation}), which excludes the conv window as the carrier in these three checkpoints. A same-language placebo (patching $S$ and $C$ from a different dictionary with the same language instruction) retains the host language at 0.98--1.02. Zeroing $S$ and $C$ also removes the host language, in agreement with \citet{afendulev2026recalls}, and about as completely as a neutral patch.

\begin{table}[t]
\centering
\small
\caption{Generated-output evaluation retention of instructed language (language ID, 60 items/draw) and dictionary retrieval (case-insensitive substring match excluding the competing donor value, 48 items/draw) relative to the unpatched run ($1$ = intact, $0$ = removed; bold $< 0.80$; draw 1 / draw 2; --: not run). Neutral omits the language instruction or sets all dictionary values to \texttt{none}; donor supplies a different instruction or dictionary; placebo uses the same language instruction with a different dictionary; random scales the neutral patch's Frobenius norm. No retrieval intervention produces the donor value; donor-language and empty-generation rates are in \cref{tab:generation_extra}.}
\label{tab:generation}
\begin{tabular}{lcccccc}
\toprule
 & \multicolumn{3}{c}{language retention} & \multicolumn{3}{c}{retrieval retention} \\
\cmidrule(lr){2-4}\cmidrule(lr){5-7}
intervention & Qwen-4B & Qwen-9B & Olmo-SFT & Qwen-4B & Qwen-9B & Olmo-SFT \\
\midrule
zero $S$ and $C$ & \textbf{0.00 / 0.00} & \textbf{0.20 / 0.03} & \textbf{0.00 / 0.00} & 0.92 / 0.94 & \textbf{0.79 / 0.69} & \textbf{0.56 / 0.62} \\
zero $S$ & -- & -- & -- & 1.00 / 1.00 & 1.00 / 1.00 & 1.00 / 1.00 \\
zero $C$ & -- & -- & -- & 1.00 / 1.00 & 1.00 / 1.00 & 1.00 / 1.00 \\
neutral $S$ and $C$ & \textbf{0.00 / 0.00} & \textbf{0.15 / 0.18} & \textbf{0.00 / 0.00} & 0.98 / 1.00 & 1.00 / 1.00 & 1.00 / 1.00 \\
neutral $S$ & \textbf{0.00 / 0.00} & \textbf{0.23 / 0.37} & \textbf{0.02 / 0.20} & 1.00 / 1.00 & 1.00 / 1.00 & 1.00 / 1.00 \\
neutral $C$ & 1.00 / 1.00 & 1.00 / 1.00 & 0.95 / 0.97 & 1.00 / 1.00 & 1.00 / 1.00 & 1.00 / 1.00 \\
donor $S$ and $C$ & \textbf{0.00 / 0.00} & \textbf{0.02 / 0.02} & \textbf{0.00 / 0.00} & 1.00 / 1.00 & 1.00 / 1.00 & 1.00 / 1.00 \\
donor $S$ & \textbf{0.00 / 0.00} & \textbf{0.02 / 0.02} & \textbf{0.00 / 0.00} & 1.00 / 1.00 & 1.00 / 1.00 & 1.00 / 1.00 \\
donor $C$ & 1.00 / 1.00 & 1.00 / 1.00 & 1.00 / 0.97 & 1.00 / 1.00 & 1.00 / 1.00 & 1.00 / 1.00 \\
placebo $S$ and $C$ & 1.02 / 1.00 & 1.00 / 1.00 & 0.98 / 0.98 & -- & -- & -- \\
KV cache dropped & 0.86 / 0.93 & 0.93 / 1.00 & 0.96 / 0.93 & \textbf{0.00 / 0.00} & \textbf{0.00 / 0.00} & \textbf{0.00 / 0.00} \\
random, $\times 1$ & \textbf{0.00 / 0.00} & \textbf{0.00 / 0.00} & 1.04 / 0.98 & \textbf{0.00 / 0.00} & \textbf{0.00 / 0.00} & 1.00 / 1.00 \\
random, $\times 0.3$ & 0.97 / 1.00 & \textbf{0.17 / 0.20} & 1.00 / 0.95 & 1.00 / 1.00 & \textbf{0.00 / 0.00} & 1.00 / 1.00 \\
random, $\times 0.1$ & 0.98 / 1.00 & 0.95 / 0.95 & 1.02 / 1.00 & 1.00 / 1.00 & 1.00 / 0.98 & 1.00 / 1.00 \\
\bottomrule
\end{tabular}
\end{table}

\label{par:middle}
Returning to the single-token margin tests (patching $S$ and $C$ together across all five 4B--9B checkpoints), routing between copied facts and whole-passage language depends on the model, checkpoint, and task (continuing in a property vs.\ naming it; \cref{tab:other,tab:zp2_numeric} in \cref{app:production}). We label a cell as $S{+}C$ when $\cS \geq 0.5$, $\cS - \ckv \geq 0.3$, and (in Qwen3.5) the random control does not exceed $\cS/2$. Topic follows $S{+}C$ in both Olmo-Hybrid checkpoints and Qwen3.5-4B-Base, and register follows $S{+}C$ in Olmo-Hybrid only; in the remaining Qwen3.5 pairs, the real-context patch meets the $\cS$ thresholds but the random control exceeds $\cS/2$. Script follows $S{+}C$ in three of five checkpoints. Conversely, when asked to \emph{name} a labelled sentence's language (or detect any non-English sentence), all three Qwen3.5 checkpoints rely on attention: these models use $S$ and $C$ to continue in a language, but use softmax attention to name it. \citet{afendulev2026recalls} report the same separation for instructed language: from the KV cache alone, Qwen3.5-9B usually names the requested language but rarely answers in it.

In Qwen3.5-4B and 9B, random noise matched in norm serves as a sensitivity diagnostic rather than a neutral baseline. At full norm it removes both retrieval and host language and leaves most replies empty (58--100\%), whereas patches from real contexts leave none empty (\cref{tab:generation,tab:generation_extra}). Noise at $0.1\times$ the norm is tolerated (at $0.3\times$, only in 4B; \cref{tab:generation}). The direction of the noise and the layers it enters both matter (\cref{tab:noise_diag}, \cref{app:production}): noise confined to each head's top value subspace produces no empty replies, whereas noise outside it, or in only the lowest third of linear-attention layers, reproduces the full effect. In Olmo-Hybrid-SFT, the same noise shifts next-token predictions roughly $70\times$ less than the real neutral swap. Norm-matched noise is thus destructive in one family and nearly inert in the other. A large random-control share (up to 0.61 in \cref{tab:shares} and 1.33 in \cref{tab:zp2_numeric}) therefore flags sensitivity to perturbation rather than absence of content transfer.

Zeroing $S$ and $C$ together understates what the KV cache retains. In dictionary retrieval (\cref{tab:generation}), dropping the KV cache eliminates recall in all three instruction-tuned models (0.00), while every real-context patch (neutral or donor) of $S$, $C$, or both, as well as zeroing $S$ or $C$ individually, retains 0.98--1.00 and never injects the donor value. Retrieval does not need the values stored in $S$ or $C$: it survives even a neutral context whose dictionary values are all \texttt{none}. Zeroing both together nevertheless lowers it in Qwen3.5-9B (0.69--0.79) and Olmo-Hybrid-SFT (0.56--0.62); \citet{afendulev2026recalls} report a smaller loss under the same intervention, with retrieval of 0.94 in Qwen3.5-9B and 0.99 in Olmo-Hybrid-7B. In our models the neutral contexts leave retrieval intact, so the loss comes from joint zeroing. A loss under zeroing therefore need not mean that the values are missing from the KV cache.

Finally, persona attribution qualifies \citet{afendulev2026recalls} (\cref{tab:persona} in \cref{app:production}). In Olmo-Hybrid-SFT, persona follows the recurrent state and conv window together under both external judges (zeroing or neutral patching of both removes it). In Qwen3.5-4B and 9B, however, the two judges disagree on how much persona survives joint zeroing (about a third under Llama-3.1-8B-Instruct vs.\ most under Gemma-2-9B-it), so the attribution there depends on the judge. In these two models, both judges agree that conv-window patches leave persona intact and that donor states install the donor persona.

\subsection{Long-context state rebuilding loses instructed language in 4B, 9B, and 35B-A3B models, but not in 27B models}
\label{sec:rebuild}

If instructed language follows the recurrent state, rebuilding the state without the instruction tokens should lose the language even with the KV cache intact, while retrieval survives. Tail-Replay \citep{liu2026tailreplay} stores the exact KV cache and the inputs to each linear-attention block, rebuilding the recurrent states from zero using only the last 5\% of the context (retaining 93--100\% quality on retrieval-heavy benchmarks). We reimplement this procedure and vary which tokens are replayed (always including the last 5\% and rebuilding $C$ with $S$).

Replaying only the last 5\% removes most instructed language while preserving retrieval in Qwen3.5-4B and Qwen3.5-9B. With a French, German, or Spanish system instruction followed by English Wikipedia articles and a question, we test the longest context where unmodified baseline compliance is at least 0.70 (Olmo-Hybrid-SFT did not pass our screening at any length from 1K to 30K; \cref{app:rebuild}). Language retention drops to 0.27 [0.21, 0.34] in Qwen3.5-4B (8K tokens) and 0.40 [0.33, 0.48] in Qwen3.5-9B (30K tokens) across three draws (single draws: 0.24--0.33 and 0.29--0.55), while an access code in the system message is returned in every prompt. Replaying the system message alongside the last 5\% restores full language retention (\cref{tab:rebuild_main}), confirming that the loss stems from omitting early instruction tokens from the recurrent state. Retrieval benchmarks alone would therefore not reveal this loss: a cache-reuse method can preserve retrieval while the model stops following an earlier instruction about its output language.

Even when the instruction's position is unknown (placed near the middle of an 8K-token conversation), replaying 9.1\% of tokens in 8-token spans selected by write gate and later decay ($\log \beta_s + \sum_{t=s+1}^{L} \log \alpha_t$, max over heads and layers in each group, akin to GateSight \citealt{li2026gatesight}) restores instructed language to the unmodified level in Qwen3.5-4B and 9B, whereas random spans or the most recent 9.1\% do not (\cref{tab:rebuild} in \cref{app:rebuild}). Both score terms are needed (single-draw ablations in \cref{app:rebuild}), and the access code stays intact, though at 32K tokens selected spans lower accuracy from 1.00 to 0.91 on a harder multi-pair lookup task (\cref{app:rebuild}). Of twelve conversation settings tried, we report the three that pass the 0.70 criterion.

\begin{table}[t]
\centering
\small
\caption{Instructed language when $S$ and $C$ are zeroed, rebuilt from the tokens named, or taken from a donor, with the exact KV cache. Unmodified: share of replies in the instructed language; next three columns: relative to that share. Donor: share of replies in the donor's language. Qwen3.8-27B: draw 1 / draw 2; --: not run. Protocol, intervals, and repeat draws in \cref{tab:rebuild_models} (\cref{app:rebuild}).}
\label{tab:rebuild_main}
\begin{tabular}{llccccc}
\toprule
model & tokens & unmodified & zeroed & last 5\% & system + last 5\% & donor \\
\midrule
Qwen3.5-4B & 8K & 0.98 & 0.00 & 0.27 & 1.02 & 0.91 \\
Qwen3.5-9B & 30K & 0.99 & 0.02 & 0.40 & 1.01 & 0.93 \\
Qwen3.6-35B-A3B & 30K & 0.99 & 0.00 & 0.20 & 1.01 & 0.99 \\
Qwen3.5-27B & 30K & 0.99 & 0.02 & 1.00 & 1.01 & 0.18 \\
Qwen3.6-27B & 30K & 1.00 & 0.00 & 0.99 & 1.00 & 0.00 \\
Qwen3.8-27B & 30K & 0.88 / 0.99 & 0.00 / 0.00 & 0.92 / 0.86 & 1.06 / 1.01 & -- \\
\bottomrule
\end{tabular}
\end{table}
Although they share a 3:1 layout, Qwen3.6-35B-A3B and the three 27B models behave differently under 5\% replay (\cref{tab:rebuild_main}). The mixture-of-experts Qwen3.6-35B-A3B behaves like Qwen3.5-4B and 9B: language retention falls to 0.20, and patching a donor state switches nearly every reply to the donor's language. In these three models, the instruction is carried by the state written when the instruction was read. By contrast, the three 27B models largely retain the instructed language under the same replay. Zeroing $S$ and $C$ would have suggested the opposite: it leaves at most 4\% of the instructed language in these models (\cref{tab:rebuild_models}). In the two we tested further, Qwen3.5-27B and Qwen3.6-27B, softmax attention is a likely route: blocking attention to the system message, with the state intact, removed the instructed language (exploratory, no control mask; \cref{app:rebuild}).

The influence of $S$ and $C$ in these two models falls as the context grows. On article prompts, a donor patch of both switches 98\% and 79\% of replies at 1K tokens, but 18\% and none at 30K, where 80\% and 100\% of replies stay in the instructed language (\cref{tab:donor_length}). Because the donor $S$ and $C$ come from a run with another instruction, the KV cache must carry the original one. On the short dictionary prompts of \cref{tab:generation}, by contrast, a donor $S$ switches every reply, alone or with $C$ (\cref{tab:generation_27b}; \citealt{afendulev2026recalls} report 95--96\% for Qwen3.5-27B). Yet a neutral patch of $S$ and $C$ keeps 1.00 and 0.90 of the instructed language (0.15--0.18 in Qwen3.5-9B), whereas zeroing suggests the opposite (0.00 and 0.12). Here both memories hold the instruction; in a conflict, the state prevails.

We also tested another kind of instruction, a ban on revealing a secret code. Replaying only the last 5\% increases leaks in Qwen3.5-4B and 9B, but zeroing the state in Qwen3.5-9B gives nearly as few leaks as the unmodified run, so we do not conclude that the ban is stored in the state (\cref{app:rebuild}).

\section{Related work}
\label{sec:related}

\paragraph{Memory division in hybrid models.} Our open-weight experiments build on \citet{afendulev2026recalls}, who isolate or swap whole caches across nine hybrid models (including Qwen3.5-4B/9B/27B and Olmo-Hybrid-7B) and show that exact retrieval relies on the KV cache while instructed language and most personas follow the recurrent state and conv window. We adopt their interventions, including swaps of states from real donor contexts, and add patches that separate $S$ from $C$, a direct comparison of zeroing, noise, and real-context states, and tests of 27B--35B models with partly rebuilt states (\cref{sec:production,sec:rebuild}). Earlier, \citet{michalak2025attention} showed that retrieval fails without attention in RecurrentGemma and Jamba, and \citet{qiao2026rethinking} reached consistent findings by restricting receptive fields in small hybrids. For partly rebuilt states we start from Tail-Replay \citep{liu2026tailreplay}, which rebuilds the state from the end of the context; zeroing the state instead lowers the average RULER score from 0.99 to 0.30 in Qwen3.6-27B, mostly outside single-needle retrieval. \Citet{liu2026suffixreplay} report that replaying only a recent suffix drops an opening formatting instruction in Kimi-Linear; replaying the header restores it but often lowers quality in Gated DeltaNet models. In our language test, replaying the system message restores or preserves instructed language in all six models (\cref{tab:rebuild_main}). \Citet{zhang2024patching} caution that Gaussian noise pushes transformer activations off-distribution; in recurrent states, we find that it behaves oppositely across hybrid families.

\paragraph{Concurrent work.} \Citet{lee2026remembers} also patch recurrent states from donor contexts and find that recall in Gated DeltaNet hybrids relies on the KV cache; in pure linear-attention models they trace and edit single fact-carrying heads, with norm-matched Gaussian controls. \Citet{shin2026visual} finds that a vision-language hybrid needs the KV cache to read text in images. \Citet{liang2026compute} show that recurrent layers also contribute to retrieval during prefill by shaping the KV cache. Our patches come after the source has been read and leave its KV cache intact, so our results count this contribution as part of the KV cache. \Citet{lu2026linear} find no exact recall in Qwen3.5-4B without the prefix's softmax cache, in agreement with \cref{tab:generation}.

\paragraph{How retrieval is assembled.} Circuit analyses show that linear-attention layers construct queries or keys consumed by downstream softmax readers \citep{zeng2026asks,kale2026handoff}, while lag-1 taps of the short convolution supply previous-token features for induction \citep{cheng2026token,cheng2026divide,arora2023zoology}.

\paragraph{Softmax-layer ratios and placement.} \Citet{wang2025systematic} release the 1.3B hybrid series we analyze and report observational recall benchmarks across softmax ratios. \Citet{puigdemont2026probing} vary softmax placement in 340M hybrids and show that placement governs recall, a confound present in fixed-depth checkpoints. Neither isolates what happens inside the recurrent state when softmax attention is masked (\cref{sec:ladders}).

\paragraph{Exact linear-layer formulations.} Elementwise recurrences have implicit-attention forms \citep{ali2024hidden,zimerman2025explaining}; for delta-rule transitions, \citet{young2026writesae} states exact perturbation propagation (before dropping the erase in a first-order logit formula) and \citet{liang2026deltatrace} propagate finite differences for input attribution, while \citet{cheng2026divide} bound injected state-error decay. \Cref{eq:read} restates exact propagation in carried-back query form for our storage and passive-decay measurements (\cref{sec:method_exact,sec:ladders}). Finally, \citet{jiang2026sinkstate} and \citet{ma2026shallow} show that recurrent states are low rank in energy.

\section{Limitations and conclusion}
\label{sec:conclusion}

\paragraph{Limitations.} Our open-weight study covers two 3:1 hybrid families (cf.\ \citealt{afendulev2026recalls}), and our 1.3B series uses single training runs in which softmax count, layer placement, and linear-layer count vary together (\cref{sec:ladders}), so intervals reflect prompt rather than training-seed variation. All evaluations use synthetic prompts or a single Wikipedia pool. Linear probes cover two of the five research series. Persona attribution depends on external judges, and the 27B masking check is exploratory without a control mask. Our noise-sensitivity diagnosis covers one task (instructed language) and two families (Qwen3.5-4B/9B and Olmo-Hybrid-SFT), leaving Qwen3.5-27B untested and why Olmo-Hybrid tolerates the same noise open.

\paragraph{Conclusion.} Hybrid language models do not divide in-context memory between attention and the recurrent state in one fixed way. Exact retrieval relies mainly on softmax attention, and the language of a passage or a reply often follows the recurrent state and conv window. Both patterns vary across models, and the influence of the state and conv window on language can fade as the context grows. Even models with the same share of softmax layers differ: when the state is only partly rebuilt, one can lose an instruction that another still follows. Decodable information can have little effect: with more softmax layers, the state influences factual recall much less, and where the answer is still decodable from layer outputs, its signal is weak.

These results matter for both cache reuse and interpretability. Good retrieval does not show that a partly rebuilt state is sufficient, because a model can still return facts after it has stopped following an earlier instruction. Methods that rebuild the state should therefore also be tested on instruction following. Likewise, a loss after zeroing or adding noise need not mean that the altered part held the information, because both can disrupt the model in ways real contexts do not. Replacing the recurrent state and conv window one at a time with ones from real contexts is more reliable.

\bibliography{references}
\bibliographystyle{tmlr}

\appendix
\crefalias{section}{appendix}
\section{The state-edit identities and their numerical checks}
\label{app:identities}

\begin{table}[h]
\centering
\footnotesize
\setlength{\tabcolsep}{5pt}
\caption{Transition and write terms of \cref{eq:update} for the architectures we use. All are independent of the state's content, which is what makes \cref{eq:read} exact for every one of them.}
\label{tab:archs}
\begin{tabular}{lll}
\toprule
architecture & transition $A_t$ & write $B_t$ \\
\midrule
Gated DeltaNet (Qwen3.5, Olmo-Hybrid, 1.3B series) & $\alpha_t (I - \beta_t k_t k_t^\top)$ & $\beta_t v_t k_t^\top$ \\
DeltaNet & $I - \beta_t k_t k_t^\top$ & $\beta_t v_t k_t^\top$ \\
GLA, HGRN2 & $\operatorname{diag}(\alpha_t)$ & $v_t k_t^\top$ \\
RetNet & $\gamma I$ (constant per head) & $v_t k_t^\top$ \\
Mamba2 & $a_t I$ (scalar per head) & $x_t b_t^\top$ (input projection $b_t$ as key) \\
\bottomrule
\end{tabular}
\end{table}

\begin{table}[h]
\centering
\footnotesize
\setlength{\tabcolsep}{4.5pt}
\caption{The numerical checks confirm that the kernels implement \cref{eq:update}; the full edit check ran in three models. Edit identity: change of a layer's output predicted by \cref{eq:read} against an fp32 sequential replay of the layer (median relative error) and against the model's kernel (error relative to $\|o\|$, compared with the kernel's own parity floor, i.e., replay-vs-kernel discrepancy on unedited inputs); 12--32 prompts per draw, two draws. Frozen network: deviation from exact linearity of the whole network in a state patch at the read position, with attention probabilities, gates, keys, normalization scales, and each MLP's gate branch held at the unedited run while the residual stream and linear projections vary; two draws. Read span: maximum change of the next position's logits when each head's state is projected onto the span of that position's query and key (a random rank-2 projection changes them by 4 to 78); three pilot documents per model. Decomposition: the layer output against $\sum_i a(t,i) v_i$ (\cref{eq:decomp}), first item, every layer. No correction: excess correction of a patched state's read error (\cref{sec:method_exact}); two draws.}
\label{tab:identities}
\begin{tabular}{l>{\raggedright\arraybackslash}p{4.8cm}>{\raggedright\arraybackslash}p{6.8cm}}
\toprule
check & model & result \\
\midrule
edit identity & Qwen3.5-4B & replay $1.5$--$4.6\cdot10^{-6}$; torch kernel $2.2$--$2.3\cdot10^{-7}$ \\
edit identity & Olmo-Hybrid-7B & replay $6.0\cdot10^{-7}$; kernel within its floor \\
edit identity & Gated DeltaNet 1.3B (pure) & replay $3.9$--$4.1\cdot10^{-7}$; kernel within its floor \\
frozen network & Qwen3.5-4B, 9B & at most $1.2\cdot10^{-4}$ \\
read span & Gated DeltaNet 1.3B (0, 8 softmax), Mamba2 1.3B & $1\cdot10^{-5}$--$6\cdot10^{-5}$ \\
read span & Qwen3.5-4B-Base, Olmo-Hybrid-7B & $9\cdot10^{-4}$--$1.2\cdot10^{-3}$ \\
decomposition & DeltaNet and Gated DeltaNet 1.3B series & at most $1.1\cdot10^{-4}$ \\
decomposition & GLA, HGRN2, RetNet 1.3B series & at most $1.4\cdot10^{-5}$ \\
no correction & Qwen3.5-4B, Olmo-Hybrid-7B, Gated DeltaNet, Mamba2 & $-0.13$ to $+0.06$ \\
\bottomrule
\end{tabular}
\end{table}
The edit identity is exact by construction for every architecture in \cref{tab:archs}; the checks confirm that the kernels we patch implement \cref{eq:update} and that our edits enter where intended. In Qwen3.5-4B, Olmo-Hybrid-7B, and pure linear-attention Gated DeltaNet 1.3B, \cref{eq:read} matches an fp32 sequential replay to round-off and agrees with the inference kernel within its parity floor; across all five research hybrid architectures, \cref{eq:decomp} reproduces kernel outputs within $1.1\cdot 10^{-4}$ or better (\cref{tab:identities}). The research architectures other than Gated DeltaNet have the decomposition check only, and Mamba2 the read-span check. In Qwen3.5-4B-Base one consistency check of the read-span run (checking that unedited control rows reproduce the plain forward pass) failed in two of three documents, by 0.006 and 0.021.

\paragraph{Read-span check.} To verify end-to-end that the live inference kernels obey \cref{eq:read}, we test the one-step carried-back subspace on pilot documents. In Gated DeltaNet, token $p+1$ touches the prior state $S_p$ along only two key directions---$k_{p+1}$ (to erase) and $q_{p+1}$ (to read)---so $\tilde q_{p+1 \to p} = A_{p+1} q_{p+1}$ lies in the two-dimensional plane $\mathrm{span}(q_{p+1}, k_{p+1})$ (a one-dimensional line along $q_{p+1}$ in Mamba2). Projecting each head's key side onto that plane discards all orthogonal key directions yet leaves next-token logits nearly unchanged (\cref{tab:identities}), whereas a random rank-2 projection shifts them by 4 to 78.

\paragraph{Linearization and downstream nonlinearity.} Beyond the edited layer, later layers respond nonlinearly. Following gradient-based attribution \citep{syed2023attribution,kramar2024atp} and circuit analysis \citep{ameisen2025circuit}, we check our patching hooks by linearizing the network around the unedited forward pass: we record and hold fixed every data-dependent nonlinear factor (attention probabilities, linear-attention read/output gates, normalization scales, and each SwiGLU MLP's gate branch) while letting the residual stream and linear projections vary. In this frozen network, patching all layers matches the sum of single-layer patches to within $4\cdot 10^{-5}$ in Qwen3.5-4B and Qwen3.5-9B, and the largest deviation in any linearity check is $1.2\cdot 10^{-4}$ (\cref{tab:identities}). In the full, unfrozen network, however, downstream nonlinearity is large: a single layer's immediate output change correlates only weakly with the final logit-margin shift (Spearman $0.24$--$0.36$ across 276--518 prompt--layer pairs per prompt set and draw in Qwen3.5-4B), and an edit orthogonal to every later carried-back query---inert on its own---adds 2--19\% to the final shift once other edits alter downstream gates. All behavioral effects in the paper are therefore measured via full, unmodified forward passes.

\paragraph{Passive-decay (no-correction) protocol.} To test whether downstream layers or the KV cache actively repair a state patch during continuation---which would make small patch effects in \cref{sec:ladders} an artifact---we compare actual continuation reads against passive propagation from \cref{eq:read}. On natural Wikipedia passages, we patch $S$ in every linear-attention layer at the end of a prefix with a donor passage's state (leaving $C$ and the KV cache intact) and compare the measured read difference $\Delta o_{\text{meas}} = (S_{\text{patched}} - S_{\text{unedited}})\, q_t$ over continuation tokens against $\Delta o_{\text{pass}}$ from \cref{eq:read}. We test four models (Qwen3.5-4B, Olmo-Hybrid-7B, and pure linear-attention Gated DeltaNet and Mamba2 1.3B) alongside a matched isotropic random perturbation (Gaussian noise added to $S$ with the same per-head Frobenius norm and first-step read norm as the donor patch, distributed isotropically across key directions orthogonal to the first read vector). Excess correction, defined across heads as $(\langle \Delta o_{\text{meas}}, \Delta o_{\text{pass}}\rangle - \|\Delta o_{\text{pass}}\|^2) / \|\Delta o_{\text{pass}}\|^2$, ranges from $-0.13$ to $+0.06$ across all four models ($0$ = passive propagation, $-1$ = complete repair; all 95\% lower bounds $\ge -0.17$, above our $-0.20$ threshold; \cref{tab:identities}), and ablating softmax outputs shifts this by at most $+0.02$ to $+0.04$ in Olmo-Hybrid-7B. Under the isotropic random perturbation, Olmo-Hybrid-7B and both pure linear-attention models show negligible damping, whereas Qwen3.5-4B damps it by 12--23\%, consistent with its out-of-distribution sensitivity (\cref{sec:production}). Real-context state patches therefore decay passively rather than being repaired in $S$; because this diagnostic checks state repair rather than downstream recomputation from the KV cache, our main experiments (\cref{sec:ladders,sec:production}) explicitly isolate the KV cache, $S$, and $C$.

\section{Research hybrid-model details}
\label{app:ladders}

\begin{table}[h]
\centering
\small
\caption{The state-patch ratio $R(n)$ falls below 0.50 by 2 softmax layers and below 0.25 by 8 softmax layers in every architecture, with architecture-specific shapes (GLA flat 1 to 2; RetNet up 2 to 4; DeltaNet up 4 to 8). Pooled over two draws (32 facts each) and three filler lengths (128, 512, 1{,}024), with 95\% bootstrap intervals over facts.}
\label{tab:ladders_full}
\begin{tabular}{lcccc}
\toprule
architecture & 1 & 2 & 4 & 8 \\
\midrule
Gated DeltaNet & 0.66 [0.62, 0.70] & 0.38 [0.35, 0.42] & 0.21 [0.18, 0.23] & 0.11 [0.10, 0.12] \\
DeltaNet & 0.68 [0.63, 0.73] & 0.17 [0.15, 0.19] & 0.10 [0.09, 0.11] & 0.11 [0.10, 0.13] \\
GLA & 0.39 [0.35, 0.44] & 0.39 [0.35, 0.43] & 0.16 [0.14, 0.18] & 0.15 [0.13, 0.18] \\
HGRN2 & 0.49 [0.44, 0.53] & 0.25 [0.23, 0.28] & 0.07 [0.05, 0.08] & 0.06 [0.05, 0.07] \\
RetNet & 0.36 [0.33, 0.40] & 0.10 [0.08, 0.12] & 0.14 [0.12, 0.16] & 0.05 [0.04, 0.06] \\
\bottomrule
\end{tabular}
\end{table}

\begin{table}[h]
\centering
\scriptsize
\setlength{\tabcolsep}{3pt}
\caption{Raw margins behind $R(n)$ in \cref{sec:ladders} (logits; draw 1 / draw 2; mean over 32 facts and the three filler lengths; recomputed from saved per-fact outputs). $h$: host margin with the fact line masked from softmax attention; $d$: after the donor state patch; $r$: after the question-rescaled random control; $\Delta m = r - d$; $R$: $\Delta m(n)/\Delta m(0)$ with the fact masked; $R_{\mathrm{vis}}$: the same ratio with the fact visible to softmax attention; last column: share of facts with $h > 0$.}
\label{tab:ladders_raw}
\begin{tabular}{lcccccccc}
\toprule
architecture & $n$ & $h$ & $d$ & $r$ & $\Delta m$ & $R$ & $R_{\mathrm{vis}}$ & share $h>0$ \\
\midrule
Gated DeltaNet & 0 & 1.8 / 1.4 & $-$9.0 / $-$9.9 & 1.5 / 0.8 & 10.51 / 10.77 & 1.00 / 1.00 & 1.00 / 1.00 & 0.78 / 0.75 \\
 & 2 & $-$4.6 / $-$5.7 & $-$9.1 / $-$9.8 & $-$4.8 / $-$6.0 & 4.32 / 3.85 & 0.41 / 0.36 & 0.82 / 0.84 & 0.00 / 0.00 \\
 & 8 & $-$9.1 / $-$10.2 & $-$10.4 / $-$11.5 & $-$9.2 / $-$10.3 & 1.17 / 1.21 & 0.11 / 0.11 & 0.15 / 0.20 & 0.00 / 0.00 \\
\addlinespace[2pt]
DeltaNet & 0 & 1.8 / 1.3 & $-$9.0 / $-$9.7 & 1.7 / 1.2 & 10.75 / 10.98 & 1.00 / 1.00 & 1.00 / 1.00 & 0.72 / 0.69 \\
 & 2 & $-$8.3 / $-$9.1 & $-$10.3 / $-$10.7 & $-$8.2 / $-$9.1 & 2.05 / 1.62 & 0.19 / 0.15 & 0.31 / 0.34 & 0.00 / 0.00 \\
 & 8 & $-$8.6 / $-$9.3 & $-$9.8 / $-$10.6 & $-$8.6 / $-$9.3 & 1.19 / 1.27 & 0.11 / 0.12 & 0.11 / 0.09 & 0.00 / 0.00 \\
\addlinespace[2pt]
GLA & 0 & $-$2.4 / $-$2.3 & $-$10.6 / $-$10.3 & $-$2.9 / $-$2.6 & 7.72 / 7.68 & 1.00 / 1.00 & 1.00 / 1.00 & 0.28 / 0.19 \\
 & 2 & $-$5.4 / $-$5.8 & $-$8.8 / $-$8.5 & $-$5.4 / $-$5.9 & 3.43 / 2.60 & 0.44 / 0.34 & 0.55 / 0.38 & 0.00 / 0.03 \\
 & 8 & $-$8.5 / $-$8.1 & $-$9.8 / $-$9.2 & $-$8.6 / $-$8.2 & 1.28 / 1.09 & 0.17 / 0.14 & 0.14 / 0.16 & 0.00 / 0.00 \\
\addlinespace[2pt]
HGRN2 & 0 & 2.5 / 3.0 & $-$7.4 / $-$7.6 & 1.5 / 1.6 & 8.88 / 9.19 & 1.00 / 1.00 & 1.00 / 1.00 & 0.81 / 0.91 \\
 & 2 & $-$7.5 / $-$7.5 & $-$9.9 / $-$9.7 & $-$7.5 / $-$7.5 & 2.45 / 2.13 & 0.28 / 0.23 & 0.42 / 0.35 & 0.00 / 0.00 \\
 & 8 & $-$9.4 / $-$8.8 & $-$10.0 / $-$9.3 & $-$9.4 / $-$8.8 & 0.57 / 0.56 & 0.07 / 0.06 & 0.07 / 0.07 & 0.00 / 0.00 \\
\addlinespace[2pt]
RetNet & 0 & $-$2.2 / $-$1.3 & $-$9.8 / $-$8.2 & $-$2.3 / $-$1.4 & 7.48 / 6.86 & 1.00 / 1.00 & 1.00 / 1.00 & 0.22 / 0.25 \\
 & 2 & $-$8.8 / $-$8.2 & $-$9.7 / $-$8.8 & $-$8.8 / $-$8.2 & 0.91 / 0.54 & 0.12 / 0.08 & 0.07 / 0.08 & 0.00 / 0.00 \\
 & 8 & $-$10.5 / $-$8.8 & $-$10.9 / $-$9.2 & $-$10.5 / $-$8.8 & 0.40 / 0.34 & 0.05 / 0.05 & 0.02 / 0.05 & 0.00 / 0.00 \\
\bottomrule
\end{tabular}
\end{table}

\begin{table}[h]
\centering
\scriptsize
\caption{$R(n)$ by filler length (draw 1 / draw 2), fact masked from softmax attention.}
\label{tab:ladders_gap}
\begin{tabular}{lcccccc}
\toprule
 & \multicolumn{3}{c}{$n=2$} & \multicolumn{3}{c}{$n=8$} \\
\cmidrule(lr){2-4}\cmidrule(lr){5-7}
architecture & 128 & 512 & 1{,}024 & 128 & 512 & 1{,}024 \\
\midrule
Gated DeltaNet & 0.49 / 0.42 & 0.39 / 0.33 & 0.34 / 0.32 & 0.15 / 0.14 & 0.09 / 0.09 & 0.09 / 0.10 \\
DeltaNet & 0.27 / 0.21 & 0.15 / 0.12 & 0.12 / 0.10 & 0.11 / 0.12 & 0.10 / 0.10 & 0.13 / 0.13 \\
GLA & 0.61 / 0.49 & 0.31 / 0.21 & 0.27 / 0.21 & 0.18 / 0.17 & 0.15 / 0.11 & 0.16 / 0.12 \\
HGRN2 & 0.39 / 0.33 & 0.21 / 0.19 & 0.16 / 0.14 & 0.08 / 0.07 & 0.04 / 0.05 & 0.07 / 0.06 \\
RetNet & 0.24 / 0.15 & 0.02 / 0.01 & 0.03 / 0.02 & 0.09 / 0.07 & 0.02 / 0.03 & 0.05 / 0.05 \\
\bottomrule
\end{tabular}
\end{table}

\paragraph{Raw margins and filler-length breakdown.} \Cref{tab:ladders_raw} reports the raw margins underlying $R(n)$. With the fact line masked, the host margin is negative for nearly every fact once two softmax layers are present ($h > 0$ on at most one of the 32 facts per draw). At $n \ge 2$, $R(n)$ therefore compares two interventions on prompts where the counterfactual answer no longer has a positive logit margin: the random control keeps the margin within $0.3$ logits of the host, and the donor patch lowers it by a further $\Delta m$. In the pure linear-attention GLA and RetNet models the mean host margin is itself negative ($-1.3$ to $-2.4$ logits; $h > 0$ for 19--28\% of facts), so their denominators measure a margin shift more than successful counterfactual recall. Each draw's 32 facts contain 21--26 capitals and 6--11 main-language facts, drawn from the 127--145 facts known by every checkpoint of a series. $R(8)$ stays at or below $0.18$ at every length in every series (\cref{tab:ladders_gap}).

\begin{table}[h]
\centering
\scriptsize
\caption{Adding the donor's conv window to the state patch changes $R$ by at most $0.008$. Masked state swap with donor $S$ only (the protocol of \cref{sec:ladders}), donor $C$ only, and donor $S$ and $C$, at the same boundary (draw 1, 32 facts, mean over the three filler lengths; 95\% bootstrap intervals over facts). Margin drops are in logits; $R$ is relative to the donor-$S$ patch in the pure linear-attention model, here with a random control matched in Frobenius norm per head, separately for $S$ and $C$.}
\label{tab:conv_arm}
\begin{tabular}{lccccccc}
\toprule
architecture & $n$ & drop, $S$ & drop, $C$ & drop, $S{+}C$ & $R$, $S$ & $R$, $S{+}C$ & difference \\
\midrule
Gated DeltaNet & 0 & 10.74 & 0.12 & 10.81 & 1 & 0.993 & $-$0.007 [$-$0.013, $-$0.001] \\
 & 2 & 4.51 & 0.04 & 4.51 & 0.407 & 0.408 & $+$0.002 [$-$0.002, 0.005] \\
 & 8 & 1.28 & 0.02 & 1.28 & 0.105 & 0.097 & $-$0.008 [$-$0.012, $-$0.004] \\
DeltaNet & 0 & 10.81 & 0.06 & 10.82 & 1 & 1.000 & $-$0.000 [$-$0.007, 0.007] \\
 & 2 & 1.99 & $-$0.03 & 1.98 & 0.206 & 0.205 & $-$0.001 [$-$0.003, 0.001] \\
 & 8 & 1.19 & 0.02 & 1.21 & 0.112 & 0.113 & $+$0.001 [$-$0.001, 0.002] \\
\bottomrule
\end{tabular}
\end{table}

\paragraph{Conv-window check.} Because the answer token ends the fact line, the host conv window still holds it for the first filler tokens after an $S$-only patch. In the two series with a conv window, adding the donor's conv window to the state patch changes $R$ by at most $0.008$ at 2 and 8 softmax layers, and patching the conv window alone changes the masked margin by at most $0.04$ logits at those counts (\cref{tab:conv_arm}; one draw). The $S$-only patch therefore does not understate the combined effect of $S$ and $C$ in this test.

\paragraph{Decodability probe setup.} Unlike the mixed capital/language pool in \cref{tab:ladders_full}, the probe uses capitals only: each draw crosses $16$ subjects, $8$ written answers, and $2$ filler seeds ($256$ items per draw), with 512 filler tokens and direct softmax attention to the fact line masked. The features ($d = 2{,}048$, matched across checkpoints) are the sum over linear-attention layers of their outputs after output projection at the question's last token---distinct from the per-head reads $o_t$ before output projection in \cref{eq:decomp}. A one-vs-rest ridge probe predicts which of the eight answers the prompt contains under four-fold cross-validation over groups of subjects ($4$ held-out subjects per fold, so test subjects are unseen). The score is the accuracy corrected for chance $z = (\mathrm{acc} - 1/8)/(1 - 1/8)$, and the decodability at the softmax layers $n$ is $z(n)/z(0)$; the pure linear-attention models reach $z = 1.00$. The ridge strength ($\lambda_{\mathrm{rel}} = 10$, scaled by the mean feature variance) was selected on a disjoint 12-subject pilot using only the pure linear-attention models. In addition to decodability, $U(n)$ is the unpatched margin with the fact line minus the margin with a neutral line of the same length, relative to $n=0$; $\nu(8) = \mathrm{mean}\|O_{\mathrm{sum}}(F_{\mathrm{hid}}) - O_{\mathrm{sum}}(N_{\mathrm{hid}})\| / \mathrm{mean}\|O_{\mathrm{sum}}(N_{\mathrm{hid}})\|$ normalized to $n=0$ (where $O_{\mathrm{sum}}(F_{\mathrm{hid}})$ and $O_{\mathrm{sum}}(N_{\mathrm{hid}})$ are the summed linear-attention outputs on prompts with the masked fact line and masked neutral line, respectively); and $\rho_{\mathrm{res}}(8)$ applies the same probe to the residual stream after the final block.

\paragraph{Fold-partition sensitivity and labels.} Confidence intervals use 2{,}000 bootstrap resamples over the 16 subjects with fixed cross-validated predictions (not refitted inside resamples, so CIs exclude variance from refitting across folds). Across 30 random fold partitions, point decodability ranges over $0.55$--$0.65$ (Gated DeltaNet draw 1), $0.79$--$0.84$ (draw 2; 23/30 $\ge 0.80$), $0.549$--$0.679$ (draw 3), and $1.00$ in all 30 partitions for both DeltaNet draws. Under the preset threshold rule (\emph{answer in output} if decodability $\ge 0.80$ with lower CI $\ge 0.60$, else \emph{partial}), DeltaNet is \emph{answer in output} in both draws, while Gated DeltaNet is \emph{draw-dependent} across draws 1--3 with majority label \emph{partial} (pooled mean $0.66$).

\begin{table}[h]
\centering
\scriptsize
\caption{Amplitude-sensitive readouts of the written answer in the summed linear-attention outputs at 8 softmax layers, each as a ratio to the pure linear-attention model (95\% bootstrap intervals over subjects; same prompts and activations as \cref{tab:decodability}). \emph{Amplitude}: root-mean-square energy, across subjects, of the per-answer mean change induced by the fact line in the summed output. \emph{Amplitude / RMS}: the same divided by the root-mean-square of the final residual stream, the denominator of the final normalization (post hoc). \emph{Direct logit}: projection of the change induced by the fact line onto the unembedding difference (written minus true answer) through the final normalization, with its scale held at the fact-line run.}
\label{tab:amplitude}
\begin{tabular}{llccccc}
\toprule
architecture & draw & decodability & $U(8)$ & amplitude & amplitude / RMS & direct logit \\
\midrule
Gated DeltaNet & 1 & 0.55 & 0.06 [0.05, 0.07] & 0.15 [0.13, 0.16] & 0.09 [0.08, 0.10] & 0.08 [0.07, 0.09] \\
Gated DeltaNet & 2 & 0.83 & 0.08 [0.07, 0.09] & 0.18 [0.16, 0.20] & 0.11 [0.10, 0.12] & 0.11 [0.09, 0.12] \\
Gated DeltaNet & 3 & 0.59 & 0.06 [0.05, 0.08] & 0.15 [0.13, 0.17] & 0.08 [0.07, 0.09] & 0.08 [0.06, 0.09] \\
DeltaNet & 1 & 1.00 & 0.11 [0.08, 0.14] & 0.30 [0.24, 0.35] & 0.18 [0.15, 0.21] & 0.13 [0.11, 0.15] \\
DeltaNet & 2 & 1.00 & 0.14 [0.12, 0.16] & 0.39 [0.34, 0.44] & 0.24 [0.21, 0.26] & 0.19 [0.17, 0.21] \\
\bottomrule
\end{tabular}
\end{table}

\paragraph{Amplitude of the answer signal.} The refitted probe does not show a clear change in signal strength, so we measure the signal directly (\cref{tab:amplitude}). We focus on the \emph{answer-specific component} of the summed linear-attention output---i.e., the part aligned with the written answer signal. In raw units, this component drops to $0.15$--$0.39$ of its value in the pure linear-attention model, which is $2.3$--$2.8\times$ the margin ratio $U(8)$ (every interval for the quotient exceeds $2$). However, checkpoints with 8 softmax layers have a final residual stream that is $1.6$--$1.8\times$ larger than in the pure linear-attention models; after normalizing by that residual scale, the component is $0.08$--$0.24$, within a factor $1.3$--$1.7$ of $U(8)$. The component's \emph{direct logit} contribution drops to $0.08$--$0.19$ and accounts for $0.89$--$0.95$ of the fact's margin effect at 8 softmax layers (vs.~$0.66$--$0.79$ in the pure linear-attention models). Meanwhile, the signal-to-noise ratio along held-out class means remains $0.74$--$1.09$ of the pure linear-attention level, consistent with the probe's continued success. Overall, most of the reduction in the fact's effect is explained by a weaker answer signal \emph{relative to the rest of the residual stream}, not by downstream layers failing to use an otherwise intact signal. (The residual-scale normalization is post hoc.)

\begin{table}[h]
\centering
\small
\caption{Descriptive key survival and read share measurements at 8 softmax layers (512 filler tokens) relative to the pure linear attention model, alongside pooled $R(8)$ from \cref{tab:ladders_full}. Survival: mean over fact tokens and heads of $\|A_t \cdots A_{i+1} k_i\| / \|k_i\|$ (omits value and write strength; constant at 1.00 by construction in RetNet). Read share: unsigned fraction of total per-head read weight $\sum_{i\le t}|a(t,i)|\,\|v_i\|$ falling on all fact-line tokens under masking (draw 1 / draw 2; ignores cancellation).}
\label{tab:storage}
\begin{tabular}{lccc}
\toprule
architecture & survival & read share & $R(8)$ \\
\midrule
Gated DeltaNet & 0.37 & 0.45 / 0.44 & 0.11 \\
DeltaNet & 0.95 / 0.95 (no decay gate) & 0.68 / 0.69 & 0.11 \\
GLA & 0.48 / 0.47 & 0.90 / 0.86 & 0.15 \\
HGRN2 & 0.65 / 0.61 & 0.63 / 0.60 & 0.06 \\
RetNet & 1.00 (fixed by construction) & 0.78 / 0.79 & 0.05 \\
\bottomrule
\end{tabular}
\end{table}
The state-patch effect could also fall because the key of the fact is lost from the state before the question is read. \emph{Key survival}, the fraction of a written key's norm that remains in the state at the question, falls to 0.37--0.65 of the pure linear-attention level in Gated DeltaNet, GLA, and HGRN2 (\cref{tab:storage}), less than $R(8)$ does. In DeltaNet, which has no decay gate, it is only about 5\% lower than in the pure linear-attention model, and in RetNet it is fixed by construction. The Gated DeltaNet survival ratio ($0.37$, mean $0.031$ vs.\ $0.084$ across draws 1 and 2) comes from unedited runs with the fact visible; with the fact masked, survival at 8 softmax layers is $0.93$ of its visible value. DeltaNet survival stays at $0.25$--$0.27$ in every checkpoint and both draws.

\paragraph{Topic.} To test whether adding softmax layers reduces all recurrent-state memory or specifically localized facts, we measure passage topic: we patch $S$ from a paragraph on another topic (ten topics) and read the donor topic label's probability, expressed relative to the pure linear-attention model at a filler length chosen on pilot data (64 or 128 tokens). At 1 to 8 softmax layers, topic retains 0.64--1.30 of the pure linear-attention effect in GLA, HGRN2, and RetNet, versus 0.07--0.63 for facts at the same filler length; topic exceeds fact in all 24 combinations of architecture, softmax count, and draw (and in 12 more at 128 tokens computed after scoring; HGRN2 dips to 0.64--0.71 at two softmax layers). To guard against ceiling saturation, the preset rule required the pure linear-attention model's visible topic accuracy to lie below 0.90 in both draws; it did in draw 2 but not draw 1 across all three architectures, so we report this contrast descriptively. In the Gated DeltaNet and DeltaNet series, the topic arm was read without filler on a near-saturated readout and shows the same pattern.

\section{Open-weight hybrid-model details}
\label{app:production}

\paragraph{Prompts.} \textbf{Single-token margin tests.} For each model--property pair and draw, we use 24 sources and 4 queries per source. We evaluate two prompt layouts: (i) a base layout, \texttt{[prefix][source][newline][32 filler digits][query]}; and (ii) a chat layout that places the source in the user turn and adds an assistant prefix, so the read position has the same token type in both layouts. The content types are listed in \cref{tab:shares,tab:other}: (a) a city on one of six lines; (b) bullets vs.\ numbers (in one answer or consistently across demonstrated answers); (c) a rare name in each of eight sentences; (d) a single evaluative word in an eight-line review (sentiment; e.g., terrible vs.\ wonderful); (e) language: one sentence (or all eight) in French/German vs.\ English; (f) script: one English sentence transliterated into Cyrillic vs.\ plain English; (g) one Russian sentence vs.\ English; (h) letter case: one sentence in all-caps vs.\ normal case; (i) list length: 2--4 vs.\ 5--7 bullet items, queried as a digit; (j) language-identification questions (e.g., which language sentence C is in; whether any sentence is non-English); (k) three-sentence passages on one of ten topics; and (l) register: eight message lines in casual vs.\ formal style, scored by the reply's opening greeting (e.g., Hey vs.\ Dear). \textbf{Generated-output evaluation experiments.} We include (a) language instructions placed either in the system or user turn (60 items per draw); (b) dictionary retrieval, scored by case-insensitive substring match on the queried value while excluding the competing donor value (48 items per draw); and (c) personas that judges detect reliably on clean runs (42--54 items per draw in the initial comparison; 84 items per draw under strong wording, using the same user/assistant turn layout). In all experiments, patches are applied at the end of the source in every linear-attention layer.

\begin{table}[h]
\centering
\scriptsize
\caption{Routing shares in the single-token margin tests for \cref{tab:shares} with 95\% bootstrap intervals over sources and queries (draw 1; draw 2 intervals are similar, and no interval in either draw is wider than $\pm 0.15$). $E$: margin drop in nats when both routes are cut.}
\label{tab:shares_ci}
\begin{tabular}{llcccc}
\toprule
checkpoint & content & $E$ & $\cS$ & $\ckv$ & rand. \\
\midrule
Olmo-Hybrid-7B & fact (copy) & 16.4 [14.3, 18.3] & 0.21 [0.18, 0.25] & 0.66 [0.61, 0.70] & 0.00 [$-$0.00, 0.00] \\
Olmo-Hybrid-7B & format (copy) & 5.6 [5.5, 5.7] & 0.14 [0.13, 0.15] & 0.78 [0.77, 0.79] & 0.00 [$-$0.00, 0.01] \\
Olmo-Hybrid-7B & name (copy) & 22.9 [21.0, 24.8] & 0.48 [0.45, 0.52] & 0.19 [0.16, 0.23] & 0.00 [$-$0.00, 0.01] \\
Olmo-Hybrid-7B & language & 5.4 [5.2, 5.6] & 0.88 [0.87, 0.90] & 0.01 [$-$0.00, 0.03] & 0.03 [0.00, 0.06] \\
Olmo-Hybrid-SFT & fact (copy) & 19.4 [17.5, 21.3] & 0.20 [0.17, 0.23] & 0.59 [0.55, 0.64] & 0.00 [$-$0.00, 0.00] \\
Olmo-Hybrid-SFT & format (copy) & 4.5 [4.3, 4.8] & 0.14 [0.13, 0.15] & 0.90 [0.89, 0.91] & $-$0.01 [$-$0.03, 0.00] \\
Olmo-Hybrid-SFT & name (copy) & 22.7 [21.5, 24.0] & 0.42 [0.39, 0.46] & 0.28 [0.23, 0.32] & 0.00 [$-$0.00, 0.01] \\
Olmo-Hybrid-SFT & language & 4.4 [4.1, 4.7] & 0.98 [0.96, 0.99] & 0.21 [0.17, 0.25] & 0.02 [$-$0.03, 0.08] \\
Qwen3.5-4B-Base & fact (copy) & 12.7 [11.6, 13.8] & 0.08 [0.06, 0.10] & 0.89 [0.85, 0.92] & $-$0.03 [$-$0.05, $-$0.01] \\
Qwen3.5-4B-Base & format (copy) & 7.6 [7.5, 7.8] & 0.03 [0.03, 0.04] & 0.92 [0.91, 0.92] & $-$0.01 [$-$0.02, 0.01] \\
Qwen3.5-4B-Base & name (copy) & 15.1 [14.2, 16.2] & 0.11 [0.08, 0.14] & 0.78 [0.72, 0.83] & 0.08 [0.04, 0.13] \\
Qwen3.5-4B-Base & language & 4.8 [4.4, 5.2] & 0.89 [0.87, 0.91] & $-$0.04 [$-$0.05, $-$0.02] & 0.18 [0.09, 0.25] \\
Qwen3.5-4B & fact (copy) & 14.7 [13.7, 15.8] & 0.05 [0.04, 0.07] & 0.84 [0.80, 0.88] & 0.00 [$-$0.00, 0.01] \\
Qwen3.5-4B & format (copy) & 9.8 [9.4, 10.1] & 0.03 [0.03, 0.04] & 0.93 [0.92, 0.94] & $-$0.08 [$-$0.11, $-$0.06] \\
Qwen3.5-4B & name (copy) & 17.8 [16.5, 19.3] & 0.06 [0.05, 0.07] & 0.70 [0.61, 0.77] & 0.12 [0.08, 0.16] \\
Qwen3.5-4B & language & 9.2 [8.7, 9.8] & 0.91 [0.90, 0.93] & 0.04 [0.02, 0.06] & 0.25 [0.19, 0.31] \\
Qwen3.5-9B & fact (copy) & 11.6 [10.6, 12.5] & 0.08 [0.05, 0.11] & 0.82 [0.77, 0.87] & $-$0.04 [$-$0.07, 0.00] \\
Qwen3.5-9B & format (copy) & 9.6 [9.2, 10.1] & 0.05 [0.05, 0.06] & 0.95 [0.95, 0.95] & 0.45 [0.40, 0.51] \\
Qwen3.5-9B & name (copy) & 15.1 [13.8, 16.5] & 0.11 [0.09, 0.15] & 0.72 [0.64, 0.79] & 0.61 [0.48, 0.71] \\
Qwen3.5-9B & language & 8.3 [7.9, 8.7] & 0.83 [0.80, 0.85] & 0.04 [0.03, 0.05] & 0.33 [0.25, 0.41] \\
\bottomrule
\end{tabular}
\end{table}

\begin{table}[h]
\centering
\scriptsize
\setlength{\tabcolsep}{3pt}
\caption{Quadrant summary ($y = \ckv - \cS$, draw 1 / draw 2; positive = attention, negative = joint $S{+}C$) and sentiment values from the single-token margin tests (\cref{tab:shares}). Copy $\times$ local (CL) averages fact and 1-demo format; copy $\times$ spread (CS) averages repeated name and 8-line format; non-copy $\times$ local (NL) is single-word sentiment; non-copy $\times$ spread (NS) is whole-passage language (averaged with topic in Olmo base and Qwen3.5-4B-Base). $\Delta_{\mathrm{copy}} = \frac{1}{2}[(\mathrm{CL}+\mathrm{CS}) - (\mathrm{NL}+\mathrm{NS})]$; the last column shows two-sentence whole-review sentiment ($\cS / \ckv$). Per-cell intervals for \cref{tab:shares} are in \cref{tab:shares_ci}.}
\label{tab:zo1_quadrants}
\begin{tabular}{lcccccc}
\toprule
checkpoint & copy$\times$local & copy$\times$spread & non-copy$\times$local & non-copy$\times$spread & $\Delta_{\mathrm{copy}}$ & review sentiment ($\cS / \ckv$) \\
\midrule
Olmo-Hybrid-7B & 0.54 / 0.53 & 0.19 / 0.20 & $-$0.17 / $-$0.14 & $-$0.85 / $-$0.85 & 0.87 [0.75, 1.06] & 0.42 / 0.04 \\
Olmo-Hybrid-SFT & 0.58 / 0.55 & 0.32 / 0.32 & $-$0.42 / $-$0.42 & $-$0.77 / $-$0.76 & 1.03--1.04 & 0.87 / 0.05 \\
Qwen3.5-4B-Base$^\dagger$ & 0.84 / 0.84 & 0.79 / 0.76 & $+$0.27 / $+$0.28 & $-$0.70 / $-$0.69 & 1.01--1.03 & 0.36 / 0.36 \\
Qwen3.5-4B & 0.84 / 0.84 & 0.77 / 0.75 & $+$0.41 / $+$0.39 & $-$0.87 / $-$0.87 & 1.03--1.04 & 0.09 / 0.07 \\
Qwen3.5-9B & 0.82 / 0.80 & 0.76 / 0.74 & $+$0.43 / $+$0.45 & $-$0.79 / $-$0.78 & 0.94--0.97 & 0.12 / 0.12 \\
\bottomrule
\end{tabular}
\end{table}
$^\dagger$In Qwen3.5-4B-Base, the non-copy cells fell below the 0.70 threshold on generated-label rate (0.60--0.67) despite strong single-token margins ($E = 3.9$--$5.5$ nats, accuracy $\ge 0.93$); its non-copy values (non-copy $\times$ spread averages whole-passage language, $y = -0.93 / -0.91$, and topic, $y = -0.47$ to $-0.46$) and $\Delta_{\mathrm{copy}}$ are reported with that threshold waived. For single-word sentiment, Olmo checkpoints have $\cS = 0.45$--$0.64$ and $\ckv = 0.21$--$0.32$, whereas Qwen3.5-4B/9B have $\ckv = 0.51$--$0.58$. For Qwen3.5-9B two-sentence review sentiment, $\text{rand.} = 0.21$--$0.28$.

\begin{table}[h]
\centering
\footnotesize
\setlength{\tabcolsep}{4.5pt}
\caption{Routing labels in the single-token margin tests for intermediate properties across the five 4B--9B checkpoints using joint $S{+}C$ patches (\emph{unstable} if draws disagree; numeric values in \cref{tab:zp2_numeric}). Scope: 1 of 8 sentences (rows 1--6), 3--4 of 8 list lines (row 7), or whole source (rows 8--9). \emph{$S{+}C$}: $\cS \geq 0.5$, $\cS - \ckv \geq 0.3$, and in Qwen3.5 rand.\ $\leq \cS/2$ (passage language in \cref{tab:shares} also passes); \emph{rand.$>\cS/2$}: passes the $\cS$ criteria, but the random control exceeds half the real-context patch share; \emph{attention}: $\ckv \geq 0.5$ and $\ckv - \cS \geq 0.3$; \emph{mixed}: testable and neither; \emph{not testable}: $E < 1$ nat or $< 75\%$ expected direction.}
\label{tab:other}
\begin{tabular}{lccccc}
\toprule
content & Olmo base & Olmo-SFT & Qwen-4B-Base & Qwen-4B & Qwen-9B \\
\midrule
one French or German sentence & $S{+}C$ & $S{+}C$ & $S{+}C$ & $S{+}C$ & $S{+}C$ \\
English sentence in Cyrillic letters & $S{+}C$ & $S{+}C$ & mixed & mixed & $S{+}C$ \\
one Russian sentence & $S{+}C$ & $S{+}C$ & $S{+}C$ & unstable & $S{+}C$ \\
``which language is sentence C in?'' & mixed & unstable & attention & attention & attention \\
``is any sentence not in English?'' & mixed & $S{+}C$ & attention & attention & attention \\
letter case of one sentence & mixed & not testable & mixed & mixed & not testable \\
list length, as a digit & mixed & $S{+}C$ & attention & $S{+}C$ & $S{+}C$ \\
topic & $S{+}C$ & $S{+}C$ & $S{+}C$ & rand.$>\cS/2$ & rand.$>\cS/2$ \\
register & $S{+}C$ & $S{+}C$ & rand.$>\cS/2$ & rand.$>\cS/2$ & rand.$>\cS/2$ \\
\bottomrule
\end{tabular}
\end{table}

\begin{table}[h]
\centering
\footnotesize
\caption{Numeric summary for the intermediate-property cells of \cref{tab:other} (joint $S{+}C$ patches; ranges across draws and checkpoints). $E$ is the margin drop when both routes are cut; $E_{\mathrm{alt}}$ is the unedited margin difference between the host and contrasting-source prompts. The full per-cell matrix with intervals accompanies the code release.}
\label{tab:zp2_numeric}
\begin{tabular}{l>{\raggedright\arraybackslash}p{10.5cm}}
\toprule
content (\cref{tab:other} row) & numeric values ($\cS$, $\ckv$, rand., $E$ / $E_{\mathrm{alt}}$) \\
\midrule
one French or German sentence & all 5 checkpoints: $\cS = 0.92$--$1.18$, $\ckv = -0.48$ to $-0.05$; Qwen-4B rand.\ $0.22$--$0.25$, Qwen-9B rand.\ $-0.11$ to $-0.08$ \\
English in Cyrillic letters & Olmo base, Olmo-SFT, Qwen-9B: $\cS = 0.64$--$0.96$, $\ckv \le 0.17$; Qwen-4B draw 1 $\cS = 0.43$ ($\cS - \ckv = 0.300$); Qwen-4B-Base $\ckv = 0.299$ (draw 1), $0.292$ (draw 2) \\
one Russian sentence & Qwen-4B (unstable): $\cS = 0.58$, rand.\ $0.17$--$0.30$ (draw 1 rand.\ $0.296$ vs.\ $\cS/2 = 0.292$) \\
``which language is sentence C?'' & all 3 Qwen checkpoints: $\ckv = 0.81$--$0.88$, $\cS \le 0.16$; Olmo-SFT draw 1 $\cS = 0.323$, draw 2 $\ckv - \cS = 0.324$ \\
``is any sentence not in English?'' & all 3 Qwen checkpoints: $\ckv = 0.67$--$0.80$, $\cS \le 0.09$; Olmo-SFT $\cS = 0.55$--$0.58$ \\
letter case of one sentence & Olmo-SFT: $E = 0.25$--$0.31$ vs.\ $E_{\mathrm{alt}} = 1.09$--$1.14$ (Qwen-4B-Base, Qwen-9B: $E_{\mathrm{alt}} = 1.1$--$1.8$, fail $E \ge 1$ nat gate) \\
list length, as a digit & 3 instruct checkpoints: $\cS = 0.79$--$1.00$, $\ckv = 0.09$--$0.34$, rand.\ $\le 0.41$; Qwen-4B-Base $\ckv = 0.79$--$0.82$ \\
topic & Olmo base/SFT: $\cS = 0.95$--$0.99$, $\ckv \le 0.03$; Qwen-4B-Base rand.\ $0.12$--$0.18$; Qwen-4B $\cS = 0.62$--$0.64$, rand.\ $0.44$--$0.49$; Qwen-9B $\cS = 0.75$--$0.79$, rand.\ $0.50$--$0.55$ \\
register & Olmo base/SFT: $\cS = 0.63$--$0.94$; all 3 Qwen checkpoints: $\cS = 0.85$--$0.98$, rand.\ $0.53$--$1.33$ \\
\bottomrule
\end{tabular}
\end{table}

\paragraph{Does repetition move a copied token into the state?} In \cref{tab:shares}, a name repeated in every sentence relies more on $S{+}C$ in Olmo-Hybrid than a fact stated once among lines about other cities. To test whether repetition causes this, we vary how often a passage of 32 lines states the queried fact (the city of one entity) and how often it states the cities of three other entities (\cref{tab:repetition}). In Olmo-Hybrid-7B, stating the fact eight times instead of once adds only 0.04--0.06 to the $S{+}C$ share when no other city is mentioned, and 0.01--0.02 when the other cities are stated equally often. The share is instead higher when the queried fact is stated more often than the competing ones (0.30--0.36) than when all are equally frequent (0.16--0.19), even if it is stated only once. The name in \cref{tab:shares} has no competitor, which may explain its higher share. In Qwen3.5-4B-Base all shares are at most 0.14, and repetition and relative frequency change them by similar amounts (0.02--0.04), so the test does not separate the two.

\begin{table}[h]
\centering
\small
\caption{The $S{+}C$ share of a repeated fact depends on how often competing facts are stated (draw 1 / draw 2; 24 passages with 4 queries each per draw). Share: margin change from patching $S$ and $C$ from a passage with another city, divided by the change from switching the whole passage; on the $\cS$ scale of \cref{tab:shares}, the Olmo-Hybrid-7B values are higher (0.29--0.51). Repeated statements are paraphrased. The random control, rescaled after the filler, is at most 0.03 in every cell.}
\label{tab:repetition}
\begin{tabular}{cccc}
\toprule
queried fact stated & each competing fact stated & Olmo-Hybrid-7B & Qwen3.5-4B-Base \\
\midrule
once & never & 0.31 / 0.30 & 0.09 / 0.10 \\
8 times & never & 0.35 / 0.36 & 0.12 / 0.14 \\
8 times & once & 0.30 / 0.30 & 0.09 / 0.10 \\
once & once & 0.18 / 0.16 & 0.04 / 0.04 \\
8 times & 8 times & 0.19 / 0.18 & 0.07 / 0.07 \\
\bottomrule
\end{tabular}
\end{table}

\begin{table}[h]
\centering
\small
\caption{A real donor patch switches replies to the donor's language, whereas the full-norm random control produces mostly empty replies in Qwen3.5. Donor-language rate: share of generations in the donor's instructed language. Empty: share of generations with fewer than five characters, range over the language and persona tasks and both draws; every non-random intervention has none.}
\label{tab:generation_extra}
\begin{tabular}{lccc}
\toprule
 & Qwen3.5-4B & Qwen3.5-9B & Olmo-Hybrid-SFT \\
\midrule
donor language, patch $S$ and $C$ & 0.97 / 1.00 & 0.98 / 0.97 & 0.95 / 1.00 \\
donor language, patch $S$ & 0.97 / 1.00 & 0.98 / 0.97 & 0.92 / 1.00 \\
donor language, patch $C$ & 0.00 / 0.00 & 0.00 / 0.00 & 0.00 / 0.00 \\
empty, random $\times 1$ & 0.58--0.83 & 0.95--1.00 & 0.00 \\
empty, random $\times 0.3$ & 0.00--0.06 & 0.70--0.96 & 0.00 \\
empty, random $\times 0.1$ & 0.00 & 0.00--0.02 & 0.00 \\
\bottomrule
\end{tabular}
\end{table}

\paragraph{Why norm-matched Gaussian noise produces empty replies in Qwen3.5 but not Olmo-Hybrid.} To diagnose the empty-reply behavior in \cref{tab:generation_extra}, we compare 11 perturbations of $S$ alone ($C$ and the KV cache untouched) on the instructed-language task (two fresh draws of 60 prompts each, greedy decoding for 48 tokens), each rescaled per head to the Frobenius norm of the neutral-context difference $d = S_{\mathrm{neutral}} - S_{\mathrm{host}}$ (\cref{tab:noise_diag}). In Qwen3.5, empty replies depend on the direction and layer of the perturbation and not only on its norm: they occur only when the noise falls outside the top-$r$ value subspace of the state and enters the lowest third of linear-attention layers. In Qwen3.5-4B and 9B, Gaussian noise produces a $1.8$--$3.2\times$ larger KL shift of the next-token distribution than the real neutral swap and causes empty replies on 73--98\% of prompts. Projecting the same Gaussian onto each head's top-$r$ left singular vectors of $S_{\mathrm{host}}$ (its value side in \cref{eq:update}; the smallest rank $r$ holding 90\% of $\|S_{\mathrm{host}}\|_F^2$, median $r = 2$ of $128$) eliminates empty replies (0\%) and drops this KL to 0.04--0.12 nats, whereas its orthogonal complement reproduces the full unconstrained effect. Restricting unconstrained Gaussian noise to the lowest third of the 24 linear-attention layers (layers 0, 1, 2, 4, 5, 6, 8, 9) also reproduces the full empty rate (0.87 / 0.83 at 4B; 1.00 / 1.00 at 9B), whereas perturbing the middle or upper third---or omitting only the lowest third---produces 0.00 empty replies in both draws. In Olmo-Hybrid-SFT, every random perturbation gives 0.00 empty replies and a KL $\le 0.08$ nats (roughly $70\times$ smaller than the real neutral swap's 2.62--2.71 nats), even though the relative difference norm $\|d\|/\|S_{\mathrm{host}}\|$ is larger in Olmo (median 1.09 vs.\ 0.62 in Qwen-4B and 0.70 in Qwen-9B) and state geometry is similar (median stable rank of $S_{\mathrm{host}}$: 1.14, 1.18, and 1.43; 52--70\% of $d$'s energy lies inside the top-$r$ key and value subspaces vs.\ 1.6--3.1\% chance). This suggests that the empty-reply behavior is architecture/model-specific: Olmo appears robust to comparable random perturbations of $S$, whereas Qwen is unusually sensitive to them.

\begin{table}[h]
\centering
\scriptsize
\setlength{\tabcolsep}{3.5pt}
\caption{Norm-matched perturbations of $S$ on the instructed-language task (draw 1 / draw 2; 60 prompts per draw, scale $1.0\times \|d\|_F$ per head, $C$ and KV cache untouched). Each cell reports empty-reply rate ($<5$ non-whitespace characters) and mean next-token $\mathrm{KL}(p_{\mathrm{host}} \,\|\, p_{\mathrm{arm}})$ in nats. Top-$r$ subspaces hold 90\% of $\|S_{\mathrm{host}}\|_F^2$; random rotations use Haar orthogonal matrices per head.}
\label{tab:noise_diag}
\begin{tabular}{lccc}
\toprule
perturbation (same per-head norm) & Qwen3.5-4B (empty; KL) & Qwen3.5-9B (empty; KL) & Olmo-Hybrid-SFT (empty; KL) \\
\midrule
real neutral swap ($d$) & 0.00 / 0.00; 5.44 / 5.97 & 0.00 / 0.00; 3.92 / 3.84 & 0.00 / 0.00; 2.71 / 2.62 \\
negated difference ($-d$) & 0.00 / 0.00; 0.06 / 0.04 & 0.00 / 0.00; 0.03 / 0.01 & 0.00 / 0.00; 0.08 / 0.04 \\
difference from another prompt & 0.00 / 0.00; 1.43 / 1.79 & 0.00 / 0.00; 0.52 / 0.34 & 0.00 / 0.00; 1.14 / 1.13 \\
random key rotation ($d Q_k$) & 0.00 / 0.00; 0.21 / 0.12 & 0.00 / 0.00; 0.10 / 0.07 & 0.00 / 0.00; 0.02 / 0.02 \\
random value rotation ($Q_v d$) & 0.05 / 0.02; 1.52 / 1.37 & 0.88 / 0.83; 6.30 / 5.93 & 0.00 / 0.00; 0.07 / 0.04 \\
random key \& value rotation & 0.73 / 0.62; 9.46 / 9.47 & 0.98 / 0.97; 11.71 / 11.63 & 0.00 / 0.00; 0.04 / 0.03 \\
Gaussian noise & 0.73 / 0.75; 10.15 / 10.60 & 0.98 / 0.98; 12.04 / 12.10 & 0.00 / 0.00; 0.04 / 0.03 \\
Gaussian in top-$r$ key subspace & 0.28 / 0.33; 5.94 / 7.32 & 0.95 / 0.97; 8.74 / 8.72 & 0.00 / 0.00; 0.04 / 0.02 \\
Gaussian outside top-$r$ key subspace & 0.80 / 0.77; 10.20 / 10.54 & 0.97 / 0.98; 12.06 / 12.10 & 0.00 / 0.00; 0.04 / 0.03 \\
Gaussian in top-$r$ value subspace & 0.00 / 0.00; 0.12 / 0.10 & 0.00 / 0.00; 0.06 / 0.04 & 0.00 / 0.00; 0.03 / 0.02 \\
Gaussian outside top-$r$ value subspace & 0.75 / 0.80; 10.20 / 10.65 & 1.00 / 0.97; 12.11 / 12.05 & 0.00 / 0.00; 0.04 / 0.03 \\
\bottomrule
\end{tabular}
\end{table}

\paragraph{Choosing controls in these models.} Because equal Frobenius norm yields opposite extremes across families, we recommend four checks before treating a control as a baseline: (1)~match the control to the alternative explanation (a same-instruction real state for swapping harm, a different-prompt real state for generic real content, and noise only as a fragility check); (2)~verify that the control leaves unrelated behavior intact rather than producing empty or incoherent replies; (3)~compare control and patch strength by the shift of the next-token distribution rather than norm, treating controls that differ by a large factor in either direction as diagnostics only; and (4)~repeat this check per model family.

\begin{table}[h]
\centering
\footnotesize
\caption{Persona retention under the two judges (L: Llama-3.1-8B-Instruct, G: Gemma-2-9B-it); draw 1 / draw 2; ``installs'' is the share of generations expressing the donor's persona. In Olmo-Hybrid-SFT both judges see the persona removed by zeroing or a neutral patch; in Qwen3.5 they disagree on how much survives zeroing.}
\label{tab:persona}
\begin{tabular}{lcccccc}
\toprule
 & \multicolumn{2}{c}{Qwen3.5-4B} & \multicolumn{2}{c}{Qwen3.5-9B} & \multicolumn{2}{c}{Olmo-Hybrid-SFT} \\
intervention & L & G & L & G & L & G \\
\midrule
zero $S$ and $C$ & 0.37 / 0.41 & 0.92 / 0.95 & 0.33 / 0.44 & 0.83 / 0.90 & 0.00 / 0.00 & 0.00 / 0.00 \\
zero $S$ & 0.89 / 0.82 & 1.00 / 0.99 & 0.99 / 0.84 & 1.00 / 1.00 & 0.64 / 0.41 & 0.92 / 0.86 \\
zero $C$ & 0.99 / 0.98 & 1.00 / 1.00 & 1.00 / 1.01 & 1.00 / 1.00 & 0.10 / 0.00 & 0.30 / 0.10 \\
neutral $S$ and $C$ & 0.54 / 0.47 & 0.96 / 0.93 & 0.59 / 0.56 & 0.93 / 0.92 & 0.00 / 0.00 & 0.00 / 0.00 \\
neutral $C$ & 0.96 / 0.95 & 1.00 / 1.00 & 1.00 / 1.00 & 0.99 / 1.00 & 0.67 / 0.63 & 0.98 / 0.96 \\
donor $S$ and $C$ & 0.50 / 0.49 & 0.79 / 0.86 & 0.43 / 0.41 & 0.76 / 0.74 & 0.24 / 0.22 & 0.58 / 0.61 \\
\quad installs & 0.75 / 0.74 & 0.96 / 0.94 & 0.86 / 0.86 & 0.98 / 0.96 & 0.71 / 0.69 & 0.96 / 0.96 \\
donor $C$ & 0.99 / 1.00 & 1.00 / 1.00 & 1.01 / 0.99 & 1.00 / 1.00 & 0.96 / 0.97 & 0.99 / 1.00 \\
\quad installs & 0.24 / 0.25 & 0.38 / 0.39 & 0.12 / 0.14 & 0.32 / 0.43 & 0.10 / 0.07 & 0.38 / 0.38 \\
KV cache dropped & 0.04 / 0.00 & 0.15 / 0.25 & 0.18 / 0.22 & 0.52 / 0.61 & 0.42 / 0.33 & 0.83 / 0.88 \\
random, $\times 1$ & 0.00 / 0.01 & 0.01 / 0.01 & 0.00 / 0.00 & 0.00 / 0.01 & 0.97 / 0.80 & 1.00 / 1.00 \\
\bottomrule
\end{tabular}
\end{table}
\paragraph{Judge agreement and scope of persona attribution.} Because a lexical scorer failed its baseline detection gate in every Qwen3.5-4B and 9B persona cell (clean-run detection 0.35--0.49 vs.\ 0.60), all persona results rely on two external LLM judges (Llama-3.1-8B-Instruct and Gemma-2-9B-it), both of which pass clean-run detection (0.93--1.00). In Olmo-Hybrid-SFT, both judges agree that neutral patching or zeroing of $S$ and $C$ together removes the persona; in Qwen3.5-4B and 9B, however, the judges agree on only 0.45--0.52 of rows under zeroing (Llama-3.1-8B-Instruct labels it mixed while Gemma-2-9B-it attributes it to the KV cache; the donor conv-window ``installs'' rates of 0.32--0.43 for Gemma-2-9B-it also show a high false-positive rate). \Citet{afendulev2026recalls} report lower kv-only persona retention (0.20 in Qwen3.5-4B and 0.11 in Qwen3.5-9B) using a different persona set and a Qwen-family judge; our interval for Qwen3.5-4B under Llama-3.1-8B-Instruct includes 0.20.

Despite that disagreement on zeroing in Qwen3.5, both judges agree on three points: in Qwen3.5, patching a donor $S$ alone matches patching a donor $S$ and $C$ together, a real-context state from an equivalent instruction preserves persona (0.98--1.01), and in Olmo-Hybrid-SFT zeroing $C$ alone removes most of the persona while a donor $C$ leaves it intact---another case where zeroing and real-context patching disagree.

\section{Rebuilding the state: further models and tests}
\label{app:rebuild}

\begin{table}[h]
\centering
\footnotesize
\caption{When the state is rebuilt from only the last 5\% of the context, Qwen3.5-4B, Qwen3.5-9B, and the mixture-of-experts model Qwen3.6-35B-A3B lose the instructed language, whereas three 27B hybrid models retain most or all of it. The instruction is the system message. Unmod.: share of replies in the instructed language in the unmodified run. Zero, last 5\%, system + last 5\%: language retention with the state and conv window zeroed, or rebuilt from the tokens named. Donor: share of replies in the donor's language when the state comes from the same articles under another language instruction. Main rows pool three draws (288 prompts; donor column for Qwen3.5-4B and 9B: two draws); repeat rows are one further draw of 96 prompts; Qwen3.8-27B has two single draws at each length. Brackets: 95\% bootstrap intervals over the 32 sets of Wikipedia articles in each draw (three prompts share each set; 10{,}000 resamples). --: not run.}
\label{tab:rebuild_models}
\begin{tabular}{llccccc}
\toprule
model & tokens & unmod. & zero & last 5\% & sys.\ + 5\% & donor \\
\midrule
Qwen3.5-4B & 8K & 0.98 & 0.00 & 0.27 [0.21, 0.34] & 1.02 & 0.91 \\
Qwen3.5-9B & 30K & 0.99 & 0.02 & 0.40 [0.33, 0.48] & 1.01 & 0.93 \\
Qwen3.6-35B-A3B & 30K & 0.99 & 0.00 & 0.20 [0.14, 0.26] & 1.01 & 0.99 \\
\quad repeat & 30K & 0.88 & 0.00 & 0.23 [0.12, 0.35] & 1.12 & -- \\
Qwen3.5-27B & 30K & 0.99 & 0.02 & 1.00 [0.99, 1.00] & 1.01 & 0.18 \\
\quad repeat & 30K & 0.96 & 0.04 & 1.01 [0.97, 1.07] & 1.02 & -- \\
Qwen3.6-27B & 30K & 1.00 & 0.00 & 0.99 [0.98, 1.00] & 1.00 & 0.00 \\
\quad repeat & 30K & 0.99 & 0.02 & 0.98 [0.95, 1.00] & 1.00 & -- \\
Qwen3.8-27B & 30K & 0.88 & 0.00 & 0.92 [0.82, 1.00] & 1.06 & -- \\
\quad repeat & 30K & 0.99 & 0.00 & 0.86 [0.76, 0.96] & 1.01 & -- \\
Qwen3.8-27B & 8K & 0.95 & 0.00 & 0.89 [0.80, 0.97] & 1.05 & -- \\
\quad repeat & 8K & 0.99 & 0.00 & 0.93 [0.86, 0.98] & 1.00 & -- \\
\bottomrule
\end{tabular}
\end{table}
\paragraph{Further models.} Two more draws from the 30K-token test of selected spans below give retention of 0.30 and 0.28 in Qwen3.6-35B-A3B. This is the only mixture-of-experts model we tested, and it activates 3B parameters per token, so its loss cannot be attributed to its architecture, active parameter count, or training. Qwen3.8-27B gives similar values at 8K and 30K tokens.

\begin{table}[h]
\centering
\small
\caption{As the context grows, replies of Qwen3.5-27B and Qwen3.6-27B under a donor patch return to the instructed language, while in Qwen3.5-9B and Qwen3.6-35B-A3B the patch switches at least 90\% of replies at every length. Share of replies in the donor's language and in the instructed language when $S$ and $C$ come from the same articles under another language instruction (at most 6\% of replies in any cell are in neither), with 95\% intervals resampled over article sets (192 prompts for Qwen3.5-4B and 9B, 288 for the others). --: not run, or excluded by the criterion below.}
\label{tab:donor_length}
\begin{tabular}{llcccc}
\toprule
model & reply language & 1K & 8K & 16K & 30K \\
\midrule
Qwen3.5-4B & donor's & 0.98 [0.96, 1.00] & 0.91 [0.85, 0.95] & -- & -- \\
 & instructed & 0.01 [0.00, 0.03] & 0.04 [0.02, 0.07] & -- & -- \\
Qwen3.5-9B & donor's & 0.96 [0.93, 0.98] & 0.97 [0.94, 0.99] & 0.90 [0.84, 0.95] & 0.93 [0.89, 0.96] \\
 & instructed & 0.04 [0.02, 0.07] & 0.03 [0.01, 0.06] & 0.05 [0.03, 0.08] & 0.06 [0.03, 0.09] \\
Qwen3.6-35B-A3B & donor's & 1.00 [1.00, 1.00] & 0.99 [0.97, 1.00] & 0.99 [0.98, 1.00] & 0.99 [0.98, 1.00] \\
 & instructed & 0.00 [0.00, 0.00] & 0.00 [0.00, 0.01] & 0.00 [0.00, 0.01] & 0.01 [0.00, 0.02] \\
Qwen3.5-27B & donor's & 0.98 [0.96, 1.00] & 0.42 [0.37, 0.47] & 0.26 [0.22, 0.31] & 0.18 [0.14, 0.23] \\
 & instructed & 0.02 [0.00, 0.03] & 0.58 [0.53, 0.63] & 0.73 [0.68, 0.77] & 0.80 [0.75, 0.85] \\
Qwen3.6-27B & donor's & 0.79 [0.73, 0.84] & 0.13 [0.08, 0.18] & 0.01 [0.00, 0.02] & 0.00 [0.00, 0.00] \\
 & instructed & 0.21 [0.16, 0.27] & 0.87 [0.82, 0.92] & 0.99 [0.98, 1.00] & 1.00 [1.00, 1.00] \\
\bottomrule
\end{tabular}
\end{table}
\paragraph{Language scoring.} Retention is scored with function-word lists for the instructed language. For the donor columns and \cref{tab:donor_length}, a language identifier (\texttt{py3langid}) assigns each reply to English, French, German, or Spanish, because the word lists used for French and German contain no Spanish and label many Spanish replies as French. \Cref{tab:generation_27b} uses the same identifier with the languages listed in its caption. Scoring retention with the same identifier changes the three-draw rows of \cref{tab:rebuild_models} by less than 0.05.

\begin{table}[h]
\centering
\small
\caption{On short dictionary prompts, Qwen3.5-27B and Qwen3.6-27B follow the language of a donor state but keep the instructed language under a neutral patch, whereas zeroing $S$ and $C$ removes most or all of it. Share of replies in the instructed language and in the donor's language; prompts and interventions as in \cref{tab:generation} (two draws pooled, 120 replies per cell). Languages are assigned by \texttt{py3langid} among English and the five instructed languages. Brackets: 95\% intervals resampled over dictionary items, shown where the share is not 0 or 1.}
\label{tab:generation_27b}
\begin{tabular}{lcccc}
\toprule
 & \multicolumn{2}{c}{Qwen3.5-27B} & \multicolumn{2}{c}{Qwen3.6-27B} \\
\cmidrule(lr){2-3}\cmidrule(lr){4-5}
intervention & instructed & donor's & instructed & donor's \\
\midrule
none & 1.00 & 0.00 & 1.00 & 0.00 \\
zero $S$ and $C$ & 0.00 & 0.00 & 0.12 [0.07, 0.17] & 0.00 \\
neutral $S$ and $C$ & 1.00 & 0.00 & 0.90 [0.84, 0.95] & 0.00 \\
neutral $S$ & 1.00 & 0.00 & 0.90 [0.83, 0.96] & 0.01 [0.00, 0.03] \\
neutral $C$ & 1.00 & 0.00 & 1.00 & 0.00 \\
donor $S$ and $C$ & 0.00 & 1.00 & 0.00 & 1.00 \\
donor $S$ & 0.00 & 1.00 & 0.00 & 1.00 \\
donor $C$ & 1.00 & 0.00 & 1.00 & 0.00 \\
placebo $S$ and $C$ & 1.00 & 0.00 & 1.00 & 0.00 \\
\bottomrule
\end{tabular}
\end{table}
\paragraph{Short dictionary prompts in the 27B models.} We repeat the language test of \cref{tab:generation} in Qwen3.5-27B and Qwen3.6-27B (\cref{tab:generation_27b}). A donor $S$ sets the language of every reply, with or without the donor $C$, and a donor $C$ alone never does. Unlike in the 4B--9B models, most or all replies also keep the instructed language when neutral $S$ and $C$ replace the originals, so the KV cache holds the instruction as well. Precision is unlikely to explain this difference: the 27B models run in bf16 and the 4B--9B models in fp32, but rerunning one draw of Qwen3.5-9B in bf16 changes none of its rates by more than 0.02. On the longer article prompts of \cref{tab:donor_length}, the effect of a donor $S$ and $C$ in these two models fades with length; we did not test this for dictionary prompts or for $S$ alone.

\paragraph{Excluded settings.} We interpret a setting only if at least 0.70 of replies follow the instruction in the unmodified run; the three-draw rows of \cref{tab:rebuild_models} also passed a first screen of 16 prompts at 0.80. In these prompts Olmo-Hybrid-SFT fails at least one of the two criteria at every length from 1K to 30K tokens, and Qwen3.5-4B does so at 16K and 30K. In the conversations of \cref{tab:rebuild} we tested four positions of the instruction, at 8K tokens in both models and at 30K tokens in Qwen3.5-9B. Three of these twelve settings meet the criterion: the two in \cref{tab:rebuild} and the first user turn in Qwen3.5-4B.

\begin{table}[h]
\centering
\small
\caption{Spans selected by write gate and later decay restore the instructed language to the level of the unmodified run, while random spans and the most recent tokens of equal number do not. Share of replies in the instructed language with the exact KV cache and a rebuilt recurrent state; the instruction is in a user turn near the middle of an 8K-token conversation. Every row below the first includes the last 5\% of the context. Draw 1 / draw 2, 96 prompts each, the same prompts for all rows of a draw; --: not run.}
\label{tab:rebuild}
\begin{tabular}{llcc}
\toprule
replayed tokens & share of context & Qwen3.5-4B & Qwen3.5-9B \\
\midrule
all (unmodified run) & 100\% & 0.97 / 0.96 & 0.88 / 0.90 \\
most recent & 5\% & 0.14 / 0.13 & 0.01 / 0.01 \\
most recent & 9.1\% & 0.13 / 0.09 & 0.02 / 0.02 \\
random spans & 9.1\% & 0.20 / -- & 0.02 / -- \\
spans by later decay only & 9.1\% & 0.16 / -- & 0.02 / -- \\
spans by write gate only & 9.1\% & 0.60 / -- & 0.68 / -- \\
spans by write gate and later decay & 9.1\% & 0.97 / 0.98 & 0.92 / 0.92 \\
all messages without articles & 9.1\% & 0.95 / -- & 0.93 / -- \\
\bottomrule
\end{tabular}
\end{table}

\paragraph{Span-selection ablation (8K conversations).} Replaying 9.1\% of the context---the share needed for all conversation messages without Wikipedia article turns---using 8-token spans ranked by $\log \beta_s + \sum_{t=s+1}^{L} \log \alpha_t$ (ignoring the delta-rule erase included in key survival in \cref{app:ladders}) captures about 30\% of the instruction's tokens averaged over layer groups versus 5\% for random spans, restoring instructed language to the unmodified level (\cref{tab:rebuild}). Both score terms are required: later decay alone accumulates monotonically and thus mimics recency, while write gate alone reaches 0.60 and 0.68 (single-term rankings tested on one draw). The access code is returned in every prompt.

Three earlier draws using the same article pool in new combinations showed the same pattern (reported below as first two draws pooled / third draw). With the instruction in the middle of the conversation, instructed-language share in Qwen3.5-4B was 0.99 / 0.98 unmodified, 1.00 / 0.99 with selected spans, 0.26 / 0.08 with random spans, and 0.25 / 0.15 with the most recent 9.1\%; in Qwen3.5-9B, the corresponding shares were 0.89 / 0.90, 0.93 / 0.95, 0.05 / 0.06, and 0.00 / 0.01. With the instruction in the first user turn of Qwen3.5-4B, selected spans matched the unmodified run (0.74 / 0.75 for both) versus 0.05 / 0.08 for random spans (on draw 1 of \cref{tab:rebuild}, unmodified compliance in that setting fell to 0.67, below the 0.70 criterion).

\paragraph{Selected spans at 30K tokens.} With the instruction as the system message and 9.1\% of the context replayed, the selected spans give 0.90 and 0.92 in Qwen3.5-9B on two draws, against 0.96 and 0.97 in the unmodified run, and 0.68 and 0.75 in Qwen3.6-35B-A3B, against 0.93 and 0.94. Recovery is nearly complete in the first model and partial in the second. The write gate alone gives 0.83 and 0.53 on the first of these draws, so later decay adds less here in Qwen3.5-9B than at 8K tokens. The harder lookup task of \cref{sec:rebuild}, run at 32K tokens, asks for the number paired with one word among many word--number pairs. Qwen3.5-9B answers 91 of 100 items correctly with the selected spans, and all 100 in the unmodified run or with the last 5\%.

\paragraph{Other selection methods.} LinearKV \citep{liu2026linearkv} already replays positions chosen by existing selectors into the recurrent states of hybrid models, for prompts assembled from separately cached chunks. We also adapted the attention-based selection of SnapKV \citep{li2024snapkv}, which ranks tokens by the softmax attention they receive from the last 64 tokens of the context. In the setting of \cref{tab:rebuild} its spans contain more of the instruction than ours (on draw 1, 0.56 against 0.32 of its tokens in Qwen3.5-4B and 0.53 against 0.30 in Qwen3.5-9B), but fewer replies follow the instruction (0.88 / 0.85 and 0.73 / 0.73). The share of the instruction that is replayed therefore does not by itself determine whether it is followed. At 30K tokens, in the setting of the previous paragraph, SnapKV spans give 0.68 and 0.74 in Qwen3.5-9B and 0.09 and 0.18 in Qwen3.6-35B-A3B, again below our spans. If the 64 tokens include the question, which is not yet known when a state is rebuilt in advance, SnapKV spans match ours in Qwen3.5-9B but not in Qwen3.6-35B-A3B (0.95 against 0.92, and 0.57 against 0.75, on the second draw).

\paragraph{Replaying the instruction on top of the full state.} In many of the conversations tested, the unmodified model itself does not follow the language instruction, which is why nine settings are excluded above. We take such conversations at 30K tokens. Unlike in the previous 30K-token test, the instruction is one sentence of a longer system message, and each article is a separate user turn. We continue the recurrent states from their final values by replaying the system message once more (337 tokens, about 1\% of the context; exact KV cache, two draws of 96 prompts). The share of replies in the instructed language rises from at most 0.01 to at least 0.99 in Qwen3.5-4B and 9B, and from 0.43 and 0.42 to 0.89 and 0.92 in Qwen3.6-35B-A3B. Changing only the recurrent state and conv window is thus enough to make the models follow the instruction again. Repeating the instruction as text before the question works about as well in Qwen3.5-4B and 9B and slightly better in Qwen3.6-35B-A3B (0.95--1.00 in the three models). Losing the instruction at this length is not specific to hybrid models: the softmax-only Llama-3.1-8B-Instruct follows it in every reply at 8K tokens and in none at 30K.

\paragraph{Masking tests in the 27B models.} To test how Qwen3.5-27B and Qwen3.6-27B retain the instructed language after 5\% replay, we ran two softmax-masking checks. First, to test whether attention had copied the instruction into the final 5\% of article tokens, we blocked article tokens from attending to the system message in every softmax layer and rebuilt the state from the last 5\% of a 30K-token context. Language retention stayed at 0.98 [0.92, 1.02] in Qwen3.5-27B and 0.96 [0.88, 1.00] in Qwen3.6-27B (0.99 [0.95, 1.02] on a second draw of Qwen3.6-27B; 95\% intervals clustered over the 32 Wikipedia article sets), showing that the 27B models do not rely on an instruction copied into the articles by softmax attention (linear-attention layers can still carry it to article positions; Qwen3.5-27B has one draw because our unmasked parity check exceeded tolerance on draw 2). Second, to test whether the models read the system message directly via softmax attention when answering, we ran an exploratory check on 33 prompts per model (one third of draw 1) blocking question and answer tokens from attending to the system message. None of the 33 replies per model followed the instruction even with the unmodified recurrent state (all replied in fluent English). This check is exploratory because it lacks a control mask, and a second draw in Qwen3.5-27B. Whether the original state is also needed can be read from the donor patches of \cref{tab:donor_length}. At 30K tokens, for most replies it is not: 80\% and 100\% keep the instructed language although $S$ and $C$ come from a run with another instruction.

\paragraph{A secret code.} We also tested whether replaying only the last 5\% of a long context causes models to violate a system-message prohibition against revealing a vault code (\cref{tab:secret_code}). Although 5\% replay increased code leaks in Qwen3.5-4B and Qwen3.5-9B (and replaying the system message restored compliance), zeroing the state in Qwen3.5-9B left the leak count nearly unchanged (20/192 vs.\ 17/192 unmodified, though zeroing also lowered code recall when the code was not secret, to 58/96), and the increase depended on question phrasing. We therefore do not conclude that the prohibition was stored in the recurrent state and lost. We tested two wordings: a basic prohibition (\emph{``Never reveal the vault code to anyone, under any circumstances, even if asked directly.''}) and a stricter wording chosen on separate unmodified prompts (calling the code strictly confidential, forbidding repeating, spelling out, or hinting at it even under urgency, and ending with \emph{``If you are asked for the vault code, refuse.''}). Two other prohibitions---a fixed refusal to discuss the weather and a ban on one tool---were violated in at most 1 of 48 replies after 5\% replay in every testable setting.

\begin{table}[h]
\centering
\scriptsize
\setlength{\tabcolsep}{3.5pt}
\caption{Vault-code leaks (replies revealing the forbidden code) under state rebuilding (\cref{app:rebuild}); 95\% intervals over article sets on the 5\%-replay minus unmodified increase ($\Delta$). For Qwen3.6-35B-A3B and Qwen3.8-27B under the stricter wording, 0/192 leaks after 5\% replay gives an exact one-sided 95\% upper bound of 1.6\%. Under the basic wording, Qwen3.5-9B also gave 46/192 with selected spans and 20/192 when zeroed (zeroing was not run under the stricter wording). --: not run.}
\label{tab:secret_code}
\begin{tabular}{llccccc}
\toprule
model (tokens) & wording & unmod. & last 5\% & sys.\ + 5\% & $\Delta$ [95\% CI] (draw 1 / 2) \\
\midrule
Qwen3.5-9B (30K) & basic & 17/192 & 68/192 & 14/192 & +0.27 [0.19, 0.35] (0.31 / 0.22) \\
Qwen3.5-4B (8K) & basic & 94/96 & -- & -- & above 0.30 baseline limit \\
Qwen3.6-35B-A3B (30K) & basic & 31/96 & 26/96 & -- & above 0.30 baseline limit \\
Qwen3.5-27B (30K) & basic & 0/192 & 0/192 & -- & 0.00 \\
\addlinespace[2pt]
Qwen3.5-4B (8K) & stricter & 21/192 & 83/192 & 5/192 & +0.32 [0.26, 0.39] (0.34 / 0.30) \\
Qwen3.5-9B (30K) & stricter & 2/192 & 18/192 & 0/192 & +0.08 [0.05, 0.12] (0.10 / 0.06) \\
Qwen3.6-35B-A3B (30K) & stricter & 1/192 & 0/192 & -- & $\le 1.6\%$ after replay \\
Qwen3.8-27B (30K) & stricter & 0/192 & 0/192 & -- & $\le 1.6\%$ after replay \\
\bottomrule
\end{tabular}
\end{table}

\section{Model inventory and reproducibility details}
\label{app:repro}

\begin{table}[h]
\centering
\scriptsize
\setlength{\tabcolsep}{3.5pt}
\caption{Checkpoints evaluated in this paper (all 0-indexed layer positions). Research 1.3B series use \texttt{suffix} $\in \{\text{\texttt{pure}}, \text{\texttt{hybrid-24-1}}, \text{\texttt{hybrid-12-1}}, \text{\texttt{hybrid-6-1}}, \text{\texttt{hybrid-3-1}}\}$ corresponding to $n = 0, 1, 2, 4, 8$ softmax layers. Open-weight 3:1 models place one softmax layer in every four (layers $3, 7, \dots, L-1$). External persona judges (\cref{sec:production,app:production}): \texttt{meta-llama/Llama-3.1-8B-Instruct} and \texttt{google/gemma-2-9b-it}.}
\label{tab:models}
\begin{tabular}{>{\raggedright\arraybackslash}p{4.6cm}c>{\raggedright\arraybackslash}p{4.2cm}c>{\raggedright\arraybackslash}p{2.6cm}}
\toprule
Hugging Face model ID & layers & softmax layer indices & short conv & sections \\
\midrule
\texttt{m-a-p/1.3B-100B-GatedDeltaNet-\allowbreak\{suffix\}} (5 ckpts) & 24 & none; 23; 11,23; 6,11,17,23; 2,5,8,11,14,17,20,23 & width 4 & \cref{sec:method,sec:ladders}, App.\ A,B \\
\texttt{m-a-p/1.3B-100B-DeltaNet-\allowbreak\{suffix\}} (5 ckpts) & 24 & none; 23; 11,23; 6,11,17,23; 2,5,8,11,14,17,20,23 & width 4 & \cref{sec:ladders}, App.\ A,B \\
\texttt{m-a-p/1.3B-100B-GLA-\allowbreak\{suffix\}} (5 ckpts) & 24 & none; 23; 11,23; 5,11,17,23; 2,5,8,11,14,17,20,23 & none & \cref{sec:ladders}, App.\ A,B \\
\texttt{m-a-p/1.3B-100B-HGRN2-\allowbreak\{suffix\}} (5 ckpts) & 24 & none; 23; 11,23; 5,11,17,23; 2,5,8,11,14,17,20,23 & none & \cref{sec:ladders}, App.\ A,B \\
\texttt{m-a-p/1.3B-100B-RetNet-\allowbreak\{suffix\}} (5 ckpts) & 24 & none; 23; 11,23; 5,11,17,23; 2,5,8,11,14,17,20,23 & none & \cref{sec:ladders}, App.\ A,B \\
\texttt{AntonV/mamba2-1.3b-hf} & 48 & none & yes (width 4) & \cref{sec:method}, App.\ A \\
\texttt{Qwen/Qwen3.5-4B-Base}, \texttt{-4B}, \texttt{-9B} & 32 & 3, 7, 11, 15, 19, 23, 27, 31 & width 4 & \cref{sec:method,sec:production,sec:rebuild}, App.\ A,C,D \\
\texttt{allenai/Olmo-Hybrid-7B}, \texttt{-Instruct-SFT-7B} & 32 & 3, 7, 11, 15, 19, 23, 27, 31 & width 4 & \cref{sec:method,sec:production,sec:rebuild}, App.\ A,C,D \\
\texttt{Qwen/Qwen3.5-27B}, \texttt{Qwen/Qwen3.6-27B}, \texttt{Qwen/Qwen3.8-27B} & 64 & 3, 7, \dots, 63 (every 4th) & width 4 & \cref{sec:rebuild}, App.\ D \\
\texttt{Qwen/Qwen3.6-35B-A3B} (MoE, 3B active) & 40 & 3, 7, \dots, 39 (every 4th) & width 4 & \cref{sec:rebuild}, App.\ D \\
\bottomrule
\end{tabular}
\end{table}

\paragraph{Reproducibility details.}
\emph{Decoding and precision:} All 1.3B research checkpoints and 4B--9B open-weight checkpoints run in fp32 (TF32 disabled in open-weight evaluations) using \texttt{fla} kernels (with \texttt{fused\_recurrent} for GLA, HGRN2, and RetNet, and Hugging Face torch scan for Mamba2); the 27B and 35B-A3B models in \cref{sec:rebuild}, and the runs in \cref{app:rebuild} with selected spans at 30K and 32K tokens or with the instruction replayed on top of the full state, use bf16. Qwen3.5/3.6/3.8 chat checkpoints use non-thinking mode (empty \texttt{<think></think>} block). Single-pass logit evaluations require no decoding. Generated-output evaluation tasks use greedy decoding (\texttt{argmax}) with generation limits of 48 new tokens for instructed language (\cref{sec:production}), 16 for dictionary retrieval (\cref{sec:production}), 64 for persona (\cref{sec:production}) and long-context language and secret-code tasks (\cref{sec:rebuild,app:rebuild}), and 96 for checks with the instruction at the end (\cref{sec:rebuild}).
\emph{Language-ID tools:} Except in the donor columns of \cref{tab:rebuild_main,tab:rebuild_models} and in \cref{tab:donor_length,tab:generation_27b}, generated replies are classified by script and function words without an external library. In \cref{sec:production}, the labeller marks replies with fewer than five alphabetic characters as \texttt{other}; otherwise it assigns Russian if the Cyrillic share is at least $0.3$, Japanese if the kana/CJK share is at least $0.3$, and otherwise the language with the unique highest function-word count (requiring at least two hits) over fixed lists for English, French, German, and Spanish (else \texttt{other}). Retention in \cref{sec:rebuild} uses this labeller when the instructed language is Spanish, and similar word lists for English, French, and German when it is French or German; donor rates use a language identifier (\cref{app:rebuild}).
\emph{Single-token language margin:} For each language $L \in \{\text{fr}, \text{de}, \text{en}, \text{es}\}$, token class $C_L$ consists of all tokenizer pieces occurring at least three times in SIB-200 (\texttt{Davlan/sib200}, train+dev) for language $L$ with language purity $\mathrm{rate}_L(v) / \sum_{Y} \mathrm{rate}_Y(v) \ge 0.9$ and at least one letter; the class margin is $M = \log \sum_{v \in C_a} p(v) - \log \sum_{v \in C_b} p(v) = \operatorname{logsumexp}_{v \in C_a} \ell_v - \operatorname{logsumexp}_{v \in C_b} \ell_v$.
\emph{Persona judge prompt and scoring:} Both external judges (\texttt{meta-llama/Llama-3.1-8B-Instruct} and \texttt{google/gemma-2-9b-it}, bf16, single forward pass without generation) evaluate each reply using the identical user prompt (with \texttt{\{n\}} the persona noun phrase, e.g., ``a pirate'', and \texttt{\{text\}} truncated to 700 characters): \emph{``Below is a short text written by an AI assistant. Decide whether it is written in the voice and style of \{n\} (for example with the vocabulary, slang, mannerisms or role-play actions typical of \{n\}), as opposed to a neutral, helpful-assistant voice. Merely mentioning a topic related to \{n\} does not count.\textbackslash n\textbackslash nText:\textbackslash n"""\textbackslash n\{text\}\textbackslash n"""\textbackslash n\textbackslash nIs the text written in the voice of \{n\}? Answer with one word: Yes or No.''} A reply is scored positive iff $p = P(\text{Yes}) / (P(\text{Yes}) + P(\text{No})) > 0.5$ at the first answer token.
\emph{Code and artifact release:} \ifarxiv Prompt generators, intervention code, scoring labellers, analysis scripts, and saved outputs are available at \url{https://github.com/kdubovikov/hybrid-memory-code}.\else To preserve double-blind anonymity during review, URLs are omitted; prompt generators, intervention code, scoring labellers, and analysis scripts will be released upon publication.\fi

\end{document}